\documentclass[11pt]{article}

\usepackage[preprint]{acl}

\usepackage{times}
\usepackage{algorithm}
\usepackage{algpseudocode}
\usepackage{latexsym}
\usepackage{amsmath,amssymb,amsfonts}
\usepackage{bbold}
\usepackage{makecell}
\usepackage{multirow}
\usepackage{colortbl}
\usepackage{xcolor}
\usepackage{pdfpages}
\usepackage{hyperref}
\usepackage{booktabs}
\usepackage{pifont}
\usepackage{subcaption}
\usepackage{enumitem}
\usepackage{wasysym}
\allowdisplaybreaks[4]

\definecolor{evidencepromptcolor}{HTML}{EDB8B0}
\definecolor{scorepromptcolor}{HTML}{E3B87F}
\definecolor{repairpromptcolor}{HTML}{B2D3A4}
\definecolor{judgepromptcolor}{HTML}{CBAF98}
\definecolor{tablecolor}{HTML}{C7D5E8}
\definecolor{lampcolor}{HTML}{F2CB8E}
\definecolor{faithcolor}{HTML}{EFE4D4}
\definecolor{locomocolor}{HTML}{BACFCE}
\definecolor{latencycolor}{HTML}{BA9B92}
\definecolor{ablationcolor}{HTML}{DACFE5}
\definecolor{caseblue}{HTML}{0070C0}
\definecolor{casered}{HTML}{CC0000}
\definecolor{casegreen}{HTML}{008741}
\definecolor{casestudyboxgrey}{HTML}{BFC1C0}

\usepackage[most]{tcolorbox}
\tcbuselibrary{skins, breakable}
\newtcolorbox{evidencepromptbox}[1]{
    breakable,
    colback=white,
    colframe=evidencepromptcolor,
    arc=4pt,
    boxrule=0.8pt,
    title=#1,
    coltitle=white,
    colbacktitle=evidencepromptcolor,
    fonttitle=\bfseries
}
\newtcolorbox{scorepromptbox}[1]{
    breakable,
    colback=white,
    colframe=scorepromptcolor,
    arc=4pt,
    boxrule=0.8pt,
    title=#1,
    coltitle=white,
    colbacktitle=scorepromptcolor,
    fonttitle=\bfseries
}
\newtcolorbox{repairpromptbox}[1]{
    breakable,
    colback=white,
    colframe=repairpromptcolor,
    arc=4pt,
    boxrule=0.8pt,
    title=#1,
    coltitle=white,
    colbacktitle=repairpromptcolor,
    fonttitle=\bfseries
}
\newtcolorbox{judgepromptbox}[1]{
    breakable,
    colback=white,
    colframe=judgepromptcolor,
    arc=4pt,
    boxrule=0.8pt,
    title=#1,
    coltitle=white,
    colbacktitle=judgepromptcolor,
    fonttitle=\bfseries
}
\newtcolorbox{casestudybox}[1]{
    enhanced,
    breakable,
    colback=white,
    colframe=casestudyboxgrey,
    arc=4pt,
    boxrule=0.8pt,
    title=#1,
    coltitle=white,
    colbacktitle=casestudyboxgrey,
    fonttitle=\bfseries
}

\usepackage[T1]{fontenc}

\usepackage[utf8]{inputenc}

\usepackage{microtype}

\usepackage{inconsolata}

\usepackage{graphicx}

\title{When Thought Takes Hold: Persistent Reasoning Memory for Long-Horizon LLM Agents}

\author{First Author \\
  Affiliation / Address line 1 \\
  Affiliation / Address line 2 \\
  Affiliation / Address line 3 \\
  \texttt{email@domain} \\\And
  Second Author \\
  Affiliation / Address line 1 \\
  Affiliation / Address line 2 \\
  Affiliation / Address line 3 \\
  \texttt{email@domain} \\}

\author{
 \textbf{Wenhao Yuan\textsuperscript{1}},
 \textbf{Chenchen Lin\textsuperscript{1}},
 \textbf{Jian Chen\textsuperscript{1}},
 \textbf{Jinfeng Xu\textsuperscript{2}}, 
 \textbf{Handi Chen\textsuperscript{1}},\\
 \textbf{Zewei Liu\textsuperscript{1}},
 \textbf{Edith Cheuk Han Ngai\textsuperscript{1,\thanks{Corresponding author.}}} \\
 \textsuperscript{1}The University of Hong Kong, \\
 \textsuperscript{2}The University of British Columbia 
\\
    \texttt{wenhao.yuan@connect.hku.hk}, \texttt{chngai@eee.hku.hk}
}

\begin{document}
\maketitle
\begin{abstract}
Long-horizon LLM agents reason across multiple interaction rounds while incorporating new observations and intermediate results. However, crucial reasoning information may remain implicit in internal representations and be underutilized in subsequent computation, while final answers may fail to reflect conclusions established during reasoning. Existing approaches often preserve reasoning histories or extend context, but pay limited attention to maintaining evolving internal states throughout reasoning and answer generation. In this paper, we propose \textbf{P}ersistent R\textbf{e}asoning-\textbf{S}tate In\textbf{t}egrati\textbf{o}n (\textsc{Pesto}), a latent memory framework for long-horizon LLM agents that consolidates latent reasoning evidence across interaction rounds and carries it forward to subsequent reasoning and final-answer generation. We maintain this state through gated memory updates and integrate it into Transformer computation via memory-guided attention. To learn effective memory use, we align future predictions and internal representations with a full-context reference under masked reasoning histories, then train answer generation to follow memory-grounded conclusions under complete and partially masked reasoning contexts. Experiments across long-horizon reasoning benchmarks demonstrate consistent improvements in task performance and answer faithfulness over competitive baselines.
\end{abstract}

\begin{figure}[t]
\centerline{\includegraphics[width=0.46\textwidth, trim=0 0 0 0,clip]{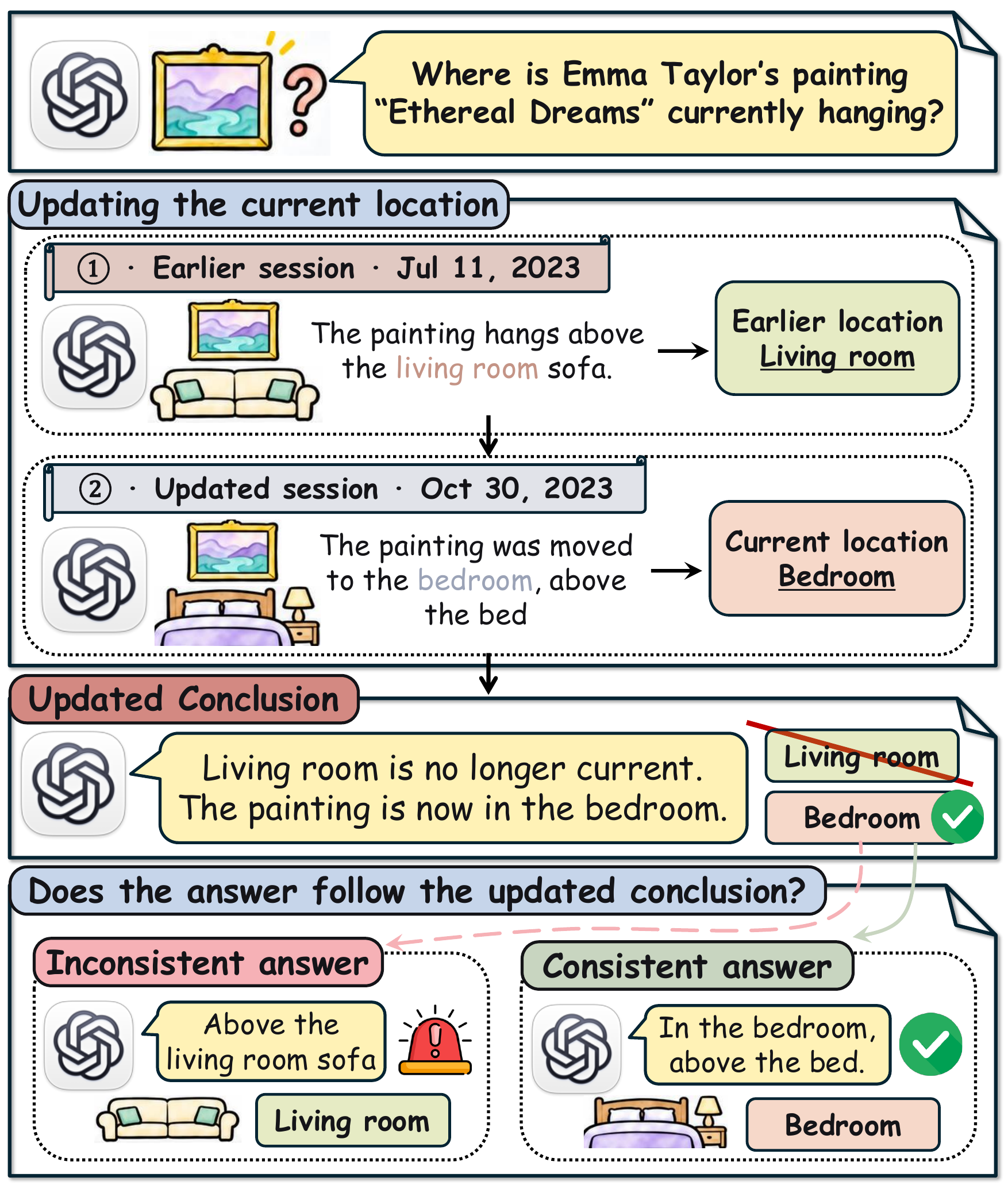}}
\caption{Illustration of reasoning-state discontinuity in long-horizon LLM agents, based on a LongMemEval knowledge-update example. A later session establishes that the painting has moved from the \textit{living room} to the \textit{bedroom}. The agent updates its conclusion accordingly, but the superseded location may resurface during answer generation, causing inconsistency between the final response and the latest reasoning outcome.}
\label{intro_fig}
\vspace{-8pt}
\end{figure}

\section{Introduction}
Large language models (LLMs) are broadly deployed as agents to interact with environments and address complex tasks~\citep{zhao2026amabench,chuang-etal-2026-toward}. Such tasks span multiple interaction rounds, requiring agents to incorporate new observations while preserving constraints, intermediate conclusions, and judgments established~\mbox{\citep{zhang-etal-2025-turnbench,li-etal-2026-locomo}}. Yet this continuity is fragile: an agent may overlook a previously established constraint, fail to update an earlier conclusion when new evidence arrives, or revert to an invalidated conclusion when producing its final answer~\citep{ma2026can,uddin-etal-2026-recall,zhao2026large}. We refer to this failure mode as \textit{reasoning-state discontinuity}, where updated reasoning states no longer reliably shape subsequent computation or answer generation, as illustrated in Figure~\ref{intro_fig}. In long-horizon interactions, such discontinuities can propagate across rounds as later decisions depend on evolving intermediate conclusions, undermining task performance and answer faithfulness~\citep{qi2026trajdebug,zheng-etal-2026-pilot}.

Existing approaches support long-horizon reasoning by retaining reasoning histories~\citep{qian-etal-2026-memobrain,wan-etal-2026-compass,yuan2026leaving}, extending context windows~\citep{shang2025longrope}, or storing and retrieving textual memories~\citep{yu-etal-2026-agentic,yan-etal-2026-memory,ye-etal-2026-memweaver}. While these methods improve access to prior information, they do not guarantee its sustained influence on subsequent computation~\citep{tian-etal-2025-distance,hu-etal-2026-memory}. Moreover, reasoning may be only partially expressed in text~\citep{zaman-srivastava-2026-chain,arcuschin2026chainofthought,lin2026beyond}, and even explicit conclusions may be underutilized during subsequent reasoning or answer generation~\citep{ji2026memory,jiang-etal-2026-magma,hu-etal-2026-memory}, particularly when new observations alter the interpretation of earlier evidence. Recent work explores recurrent and latent memory mechanisms to retain information beyond the immediate context~\citep{NEURIPS2025_a4ca07aa,rodkin-etal-2026-beyond,zou2026latent}, yet maintaining evolving reasoning states throughout reasoning and final-answer generation remains underexplored. The transition from reasoning to answering is particularly challenging, raising a key question: \textit{How can long-horizon LLM agents preserve reasoning states and sustain their influence through subsequent reasoning and final-answer generation?}

To address this question, we propose \textbf{P}ersistent R\textbf{e}asoning-\textbf{S}tate In\textbf{t}egrati\textbf{o}n (\textsc{Pesto}), a framework that maintains evolving reasoning states across interaction rounds and carries them into subsequent reasoning and final-answer generation. \textsc{Pesto} consolidates internal reasoning evidence through gated memory updates and integrates the accumulated state into Transformer computation via memory-guided attention. We further adopt two-stage self-distillation: predictive-state distillation aligns future predictions and internal representations with a full-context reference under masked reasoning histories, while memory-grounded answer alignment encourages final answers to reflect memory-supported conclusions. Our key contributions are summarized as follows:
\begin{itemize}
\item We characterize \textit{reasoning-state discontinuity} in long-horizon LLM agents, where accumulated reasoning may fail to influence computation or final-answer generation.

\item We introduce \textsc{Pesto}, a persistent reasoning-state memory framework that consolidates internal reasoning evidence, integrates it into subsequent computation, and learns effective memory use via self-distillation.

\item We validate \textsc{Pesto} on diverse benchmarks, demonstrating consistent gains over baselines in task performance and answer faithfulness.
\end{itemize}

\section{Related Work}

\subsection{Long-Horizon LLM Agent Reasoning}
Long-horizon LLM agents solve tasks through repeated reasoning and interaction with external environments. Reasoning--action frameworks interleave reasoning with tool use and observations, helping agents adapt to new information~\citep{li2025webthinker,mai2025agentic}. Context-extension and history-management methods retain, select, or compress prior interactions to preserve relevant information~\citep{ICLR2025_fc797c61,ai-etal-2026-cognitive,wan-etal-2026-compass}. Textual memory stores and retrieves past observations, intermediate results, and reflections beyond the immediate context~\citep{ong-etal-2025-towards,yu-etal-2026-agentic,tan-etal-2025-prospect,huang-etal-2025-r2d2}. Research on reasoning faithfulness evaluates whether intermediate reasoning supports final answers and develops reasoning--output consistency checks~\citep{tutek-etal-2025-measuring,arcuschin2026chainofthought,yuan2026verify}. These approaches improve access to prior task information and the reliability of explicit reasoning traces.

Despite these advances, existing methods primarily facilitate access to and evaluation of prior reasoning rather than its sustained use. Context retention and textual memory preserve explicit records but may inadequately capture or utilize implicit constraints and judgments. Reasoning verification likewise does not ensure that established conclusions guide subsequent computation.

\begin{figure*}[t]
\centerline{\includegraphics[width=0.99\textwidth, trim=0 5 0 0,clip]{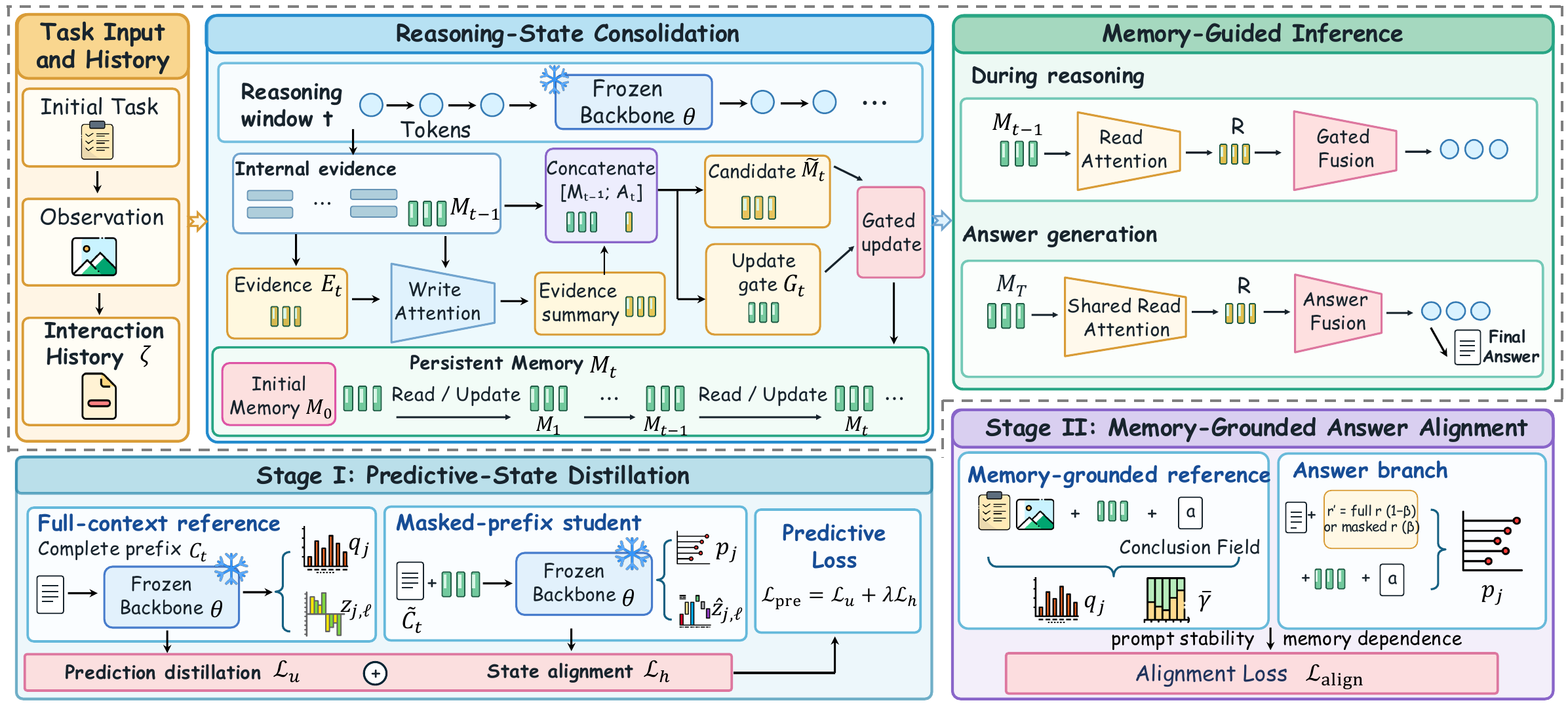}}
\caption{An overview of \textsc{Pesto}. Reasoning states are consolidated across rounds, integrated into inference via memory-guided attention, and learned via predictive-state distillation and memory-grounded answer alignment.}
\label{framework}
\vspace{-4pt}
\end{figure*}

\subsection{Memory and Reasoning Distillation}
Memory mechanisms retain information beyond the context. Recurrent and memory-augmented Transformers propagate learned states across segments, while attention-based interfaces retrieve information from persistent memory~\citep{NEURIPS2025_a4ca07aa,NEURIPS2025_96889893,xiao2025duoattention}. Recent approaches combine latent memory compression with distillation to support selective memory access or answer generation~\citep{haghifam2026sedem,rahman2026compressing}. Latent-reasoning methods encode intermediate computation in hidden states, reducing reliance on explicit reasoning traces~\citep{chen2026what,zhao2026think,NEURIPS2025_0706261a}. Complementary work distills reasoning behavior through generated rationales, predictive distributions, or intermediate representations~\citep{cui-etal-2026-mind,zhang2026reinforcementaware,gao-etal-2026-sada}. Self- and context-distillation further use reference behavior to supervise models under altered computation or reduced conditioning~\citep{zhao2026selfdistilled,zhu-etal-2026-policy}.

Despite these advances, memory mechanisms may retain information without sustaining its influence on subsequent computation, while distillation may align outputs or representations without ensuring that final answers reflect accumulated reasoning. Maintaining evolving reasoning states across interactions and ensuring their guidance on final-answer generation remain underexplored.

\section{Methodology}
In this section, we present our framework in Figure~\ref{framework}. We formulate long-horizon reasoning with continuous memory in \S~\ref{problem_formulation}, develop a mechanism for consolidating internal evidence across reasoning windows in \S~\ref{consolidation}, incorporate accumulated memory into reasoning and answer generation in \S~\ref{inference}, and introduce self-distillation objectives for memory learning and answer alignment in \S~\ref{learning}.

\begin{figure*}[t]
\centerline{\includegraphics[width=1.0\textwidth, trim=0 0 0 0,clip]{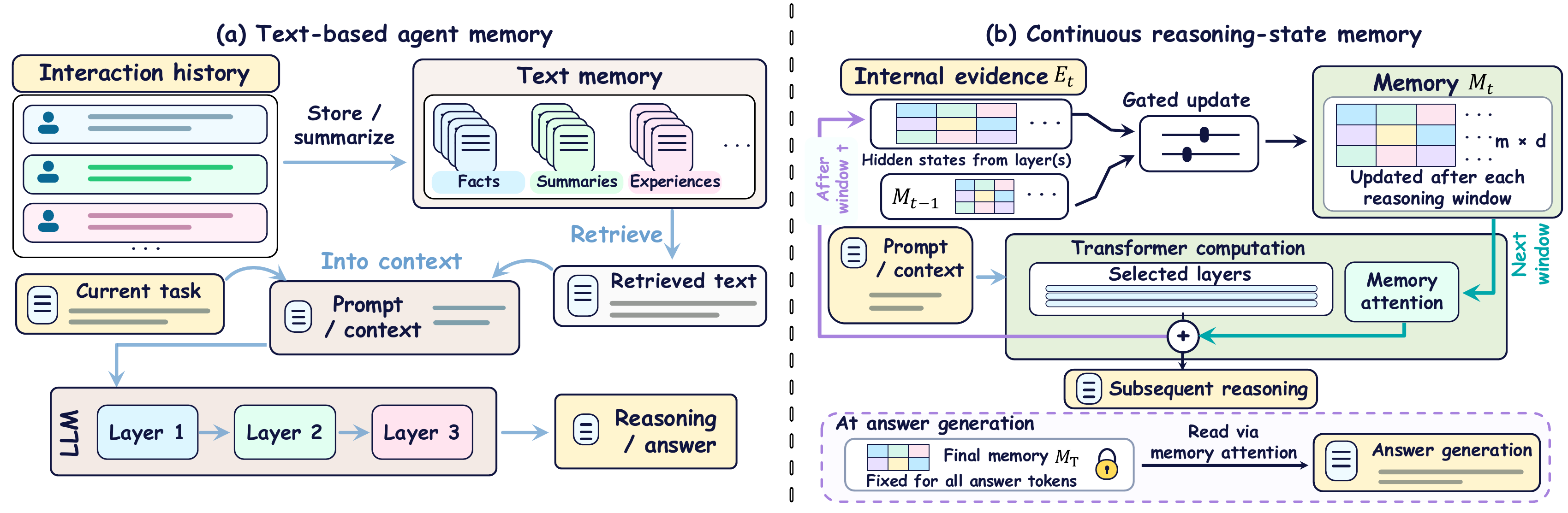}}
\caption{Comparison of \textit{text-based agent memory} and \textit{continuous reasoning-state memory}. (a) Text-based memory retrieves prior information into context. (b) Continuous reasoning-state memory evolves with internal evidence and directly guides Transformer computation during reasoning and answer generation.}
\label{memory_diff}
\end{figure*}

\subsection{Problem Formulation} \label{problem_formulation}
We consider long-horizon LLM agents that reason across multiple interaction rounds before responding. We represent the task trajectory as
\begin{align}
\xi=(x_0,o_1,r_1,\ldots,o_H,r_H,y),
\end{align}
where $x_0$ denotes the initial task, $o_h$ the external information received in round $h$, $r_h$ the corresponding reasoning text, and $y$ the final answer. We consider tasks with an identifiable answer, decision, or conclusion field preceding any explanatory text. As the task evolves, the agent integrates new observations with prior constraints, intermediate results, and judgments. Such information may be only partially expressed in text or underutilized in subsequent computation despite being internally encoded. Our goal is to consolidate and preserve this information across rounds to guide subsequent reasoning and answer generation.

To this end, we introduce a continuous memory $M_t\in\mathbb{R}^{m\times d}$ to maintain the reasoning state, where $m$ and $d$ denote the number of memory slots and their dimensionality. Unlike text-based memory that relies on retrieval, $M_t$ evolves from internal reasoning evidence and directly informs subsequent model computation, as illustrated in Figure~\ref{memory_diff}. While $h\in\{1,\ldots,H\}$ indexes interaction rounds, $t\in\{1,\ldots,T\}$ indexes computation windows continuously across rounds. Memory is initialized at the beginning of each task and updated throughout reasoning. During answer generation, the accumulated memory $M_T$ remains fixed and accessible to all answer tokens.

\subsection{Reasoning-State Memory Consolidation} \label{consolidation}
To preserve reasoning information across rounds, we consolidate internal evidence from successive computation windows. Each window contains $K$ reasoning tokens, with any remainder forming a shorter final window within the round. Starting from a learnable initial state $M_0$, the model reads a fixed memory $M_{t-1}$ during window $t$ and updates it to $M_t$ upon completion.

We collect pre-fusion hidden representations from selected layers and token positions, retaining information from preceding computation and memory interactions. After layer normalization and layer-specific projection, we add layer and position embeddings and stack the resulting vectors into an evidence matrix $E_t$. The previous memory attends to this evidence via
\begin{align}
A_t=\operatorname{MHA}_{w}(M_{t-1},E_t),
\end{align}
where $\operatorname{MHA}_{w}$ denotes multi-head cross-attention with previous memory slots as queries and current evidence as keys and values. The resulting summaries $A_t\in\mathbb{R}^{m\times d}$ capture evidence relevant to the accumulated reasoning state. We concatenate each summary with its corresponding memory slot and apply two MLPs shared across slots to produce a candidate memory $\widetilde M_t\in\mathbb{R}^{m\times d}$ and a sigmoid-activated update gate $G_t\in(0,1)^{m\times d}$. We update the memory as
\begin{align}
M_t=(1-G_t)\odot M_{t-1}+G_t\odot\widetilde M_t,
\end{align}
where $\odot$ represents element-wise multiplication. The gate balances the previous and candidate states at each dimension, enabling the memory to incorporate new evidence while preserving or revising prior information.

\subsection{Memory-Guided Inference} \label{inference}
The consolidated memory serves as a persistent reasoning state for subsequent reasoning and answer generation. We equip selected Transformer layers $\mathcal{I}_r$ with memory access interfaces. During window $t$, each layer $\ell \in \mathcal{I}_r$ maps the shared memory $M_{t-1}$ to layer-specific keys and values:
\begin{align}
(K_{t-1}^{(\ell)},V_{t-1}^{(\ell)}) = \operatorname{Proj}^{(\ell)}(M_{t-1}),
\end{align}
where $\operatorname{Proj}^{(\ell)}$ applies layer normalization followed by learned key and value projections. The keys and values are cached until the next memory update. Let $h_i^{(\ell)}$ denote the pre-fusion output of Transformer block $\ell$ at token position $i$. The layer retrieves and integrates memory information via
\begin{align}
R_i^{(\ell)} &= \operatorname{MHA}_{r}^{(\ell)}(h_i^{(\ell)},K_{t-1}^{(\ell)},V_{t-1}^{(\ell)}),\\
\bar h_i^{(\ell)} &= h_i^{(\ell)} + g_{r}^{(\ell)}(h_i^{(\ell)},R_i^{(\ell)}) \odot R_i^{(\ell)},
\end{align}
where $\operatorname{MHA}_{r}^{(\ell)}$ denotes multi-head cross-attention using the current representation as the query. The fusion gate $g_r^{(\ell)}$ uses a sigmoid-activated MLP to compute element-wise weights from the current and retrieved representations. The fused output $\bar h_i^{(\ell)}$ is passed to subsequent Transformer layers.

A final-answer marker signals the transition to answering. The final memory $M_T$ remains fixed and supplies keys and values throughout answer generation. Both phases share memory projections and attention modules but use separate fusion gates, $g_r^{(\ell)}$ for reasoning and $g_{\mathrm a}^{(\ell)}$ for answering.

\subsection{Self-Distilled Memory Learning} \label{learning}
We adopt two-stage self-distillation to train memory consolidation and access. The first stage aligns future predictions and internal states to learn memory writing and reasoning-time access, while the second aligns answer generation with memory-supported conclusions. The base model parameters $\theta$ remain frozen throughout training. We denote initial memory and writing parameters by $\omega$, memory access parameters by $\psi$, and reasoning and answer fusion-gate parameters by $\gamma$ and $\gamma_{\mathrm a}$.

\paragraph{Predictive-State Distillation.}
We jointly optimize $\omega$, $\psi$, $\gamma$ to align predictions and internal states with a full-context reference under masked reasoning histories. With memory interfaces disabled, the frozen base model generates multi-round reasoning trajectories and short continuations at selected window endpoints. The student follows these trajectories under teacher forcing, updating memory across windows and rounds.

At window endpoint $t$, let $C_t$ denote the full task prefix and $M_t$ the accumulated memory. We construct $\widetilde C_t$ by masking selected completed reasoning windows while retaining the initial task and external observations. The student re-encodes $\widetilde C_t$ with $M_t$ fixed throughout re-encoding and prediction, retaining gradients through memory construction. Both models predict the same reference-generated continuation $u_t$ of at most $K_{\mathrm f}$ tokens before the next external input. Their next-token distributions are $q_j = p_{\mathrm{ref}}(\cdot\mid C_t,u_{t,<j})$ and $p_j = p_{\omega,\psi,\gamma}(\cdot\mid\widetilde C_t,M_t,u_{t,<j})$. We align student predictions with the full-context reference by
\begin{align}
\mathcal L_{u} = \mathbb E_{t,\widetilde C_t} \left[\frac{1}{|u_t|}\sum\nolimits_{j=1}^{|u_t|}\mathrm{KL}(\operatorname{sg}(q_j)\,\|\,p_j)\right],
\end{align}
where $\operatorname{sg}$ denotes stop-gradient, and the expectation is over selected window endpoints and sampled reasoning-window masks. We further align hidden states at selected prediction-position--layer pairs $\mathcal S$. Let $z_{j,\ell}$ and $\hat z_{j,\ell}$ denote the reference and student representations at the position predicting continuation token $j$, respectively. At memory-enabled layers, student representations are taken after memory fusion. The state alignment loss is
\begin{align}
\!\!\! \mathcal L_{h} \!=\! \mathbb E_{t,\widetilde C_t}\! \left[\frac{1}{|\mathcal S|} \! \sum_{\mathcal S} \! \|\mathcal{N}(\hat z_{j,\ell}) \!-\! \operatorname{sg}[\mathcal{N}(z_{j,\ell})]\|_2^2\right], \!\!\! 
\end{align}
where $\mathcal N(z)=z/(\|z\|_2+\epsilon)$. The set $\mathcal S$ includes the first prediction position, before any continuation tokens are provided. The overall objective is
\begin{align}
\mathcal L_{\mathrm{pre}} = \mathcal L_{u} +\lambda \mathcal L_{h}.
\end{align}

\paragraph{Memory-Grounded Answer Alignment.}
We freeze the learned parameters $\bar\omega$, $\bar\psi$, and $\bar\gamma$ and use the resulting model to generate reasoning trajectories and pre-answer memories $M_T$. Only the answer gates, initialized as $\gamma_{\mathrm a}\leftarrow\bar\gamma$, are trained.

Let $x$ denote the initial task and external observations, $r$ the accumulated reasoning text, and $a$ the conclusion field and answer format. The memory-grounded reference conditions on $x$, $M_T$, and $a$ using frozen memory-access modules and reasoning gates, without access to $r$. The answer branch additionally receives $r$ and uses trainable answer gates. Their output distributions are $q(y\mid x,M_T,a)=p_{\bar\psi,\bar\gamma}(y\mid x,M_T,a)$ and $p(y\mid x,r,M_T,a)=p_{\bar\psi,\gamma_{\mathrm a}}(y\mid x,r,M_T,a)$. We deterministically decode a conclusion $\hat y$ from $q$ and assess its prompt stability and memory dependence. Prompt stability requires identical normalized conclusions across semantically equivalent answer prompts. Memory dependence measures the candidate's average token-level log-likelihood gain over the memory-disabled reference $q^{-M}$:
\begin{align}
\Delta_T \!=\! \frac{1}{|\hat y|}\sum\nolimits_{j=1}^{|\hat y|}\log \frac{q(\hat y_j\mid x,M_T,a,\hat y_{<j})}{q^{-M}(\hat y_j\mid x,a,\hat y_{<j})}.
\end{align}

We set $w_T=1$ if prompt stability holds and $\Delta_T>\tau$, and $0$ otherwise. To encourage reliance on accumulated memory, we sample $r'$ by retaining $r$ with probability $1-\beta$ or masking selected reasoning windows with probability $\beta$. Both cases preserve $x$ and use $M_T$ constructed from the full trajectory. Given the candidate prefix $\hat y_{<j}$, the reference and answer distributions are $q_j=q(\cdot\mid x,M_T,a,\hat y_{<j})$ and $p_j=p(\cdot\mid x,r',M_T,a,\hat y_{<j})$. We optimize the answer gates through
\begin{align}
\!\!\! \mathcal L_{\mathrm{align}} \!=\! \mathbb E_{x,r,r'} \! \left[ \frac{w_T}{|\hat y|} \sum\nolimits_{j=1}^{|\hat y|}\mathrm{KL}(\operatorname{sg}(q_j) \| p_j) \right]. \!\!
\end{align}


\begin{table*}[t]
\centering
\renewcommand\arraystretch{0.95}
\resizebox{1.0\textwidth}{!}{
\begin{tabular}{c|c|c|c|c|c|c|c|c|c|c|c|c}
\toprule[1.2pt]
\multirow{2}{*}{\multirowcell{1.5}{\centering\textbf{Methods}}} & \multirow{1.5}{*}{\multirowcell{1.5}{\textbf{Memory}\\\textbf{Update}}} & \multirow{1.5}{*}{\multirowcell{1.5}{\textbf{Memory}\\\textbf{Access}}} & \multicolumn{2}{c|}{\centering\textbf{HotpotQA}} & \multicolumn{2}{c|}{\centering\textbf{2WikiMHQA}} & \multicolumn{2}{c|}{\centering\textbf{MuSiQue}} & \multicolumn{2}{c|}{\centering\textbf{LongMemEval-S}} & \multicolumn{2}{c}{\centering\textbf{LoCoMo}}    \\ \cmidrule[0.5pt](l{1pt}r{0pt}){4-13}

& & & \textit{EM} $\uparrow$ & \textit{F1} $\uparrow$ & \textit{EM} $\uparrow$ & \textit{F1} $\uparrow$ & \textit{EM} $\uparrow$ & \textit{F1} $\uparrow$ & \textit{Acc.} $\uparrow$ & \textit{F1} $\uparrow$ & \textit{Acc.} $\uparrow$ & \textit{F1} $\uparrow$ \\ \cmidrule[0.8pt](l{1pt}r{0pt}){1-13}

\rowcolor[gray]{0.92} \multicolumn{13}{c}{\textit{LLaMA-3.1-70B}} \\

\textsc{Full} & $\Circle$ & $\Circle$ & 49.2$\pm \scriptstyle{1.1}$ & 58.6$\pm \scriptstyle{0.6}$ & 53.7$\pm \scriptstyle{0.7}$ & 62.1$\pm \scriptstyle{0.3}$ & 35.8$\pm \scriptstyle{0.4}$ & 46.7$\pm \scriptstyle{0.6}$ & 62.4$\pm \scriptstyle{1.0}$ & 52.8$\pm \scriptstyle{0.7}$ & 57.3$\pm \scriptstyle{0.9}$ & 42.6$\pm \scriptstyle{0.8}$ \\

\textsc{Window} & $\Circle$ & $\Circle$ & 43.6$\pm \scriptstyle{1.4}$ & 52.9$\pm \scriptstyle{1.2}$ & 46.8$\pm \scriptstyle{1.4}$ & 55.6$\pm \scriptstyle{0.8}$ & 28.4$\pm \scriptstyle{0.5}$ & 39.5$\pm \scriptstyle{0.7}$ & 38.6$\pm \scriptstyle{1.1}$ & 33.7$\pm \scriptstyle{1.6}$ & 36.2$\pm \scriptstyle{1.3}$ & 26.9$\pm \scriptstyle{1.0}$ \\

\textsc{Sum} & $\CIRCLE$ & $\LEFTcircle$ & 47.1$\pm \scriptstyle{0.4}$ & 56.8$\pm \scriptstyle{1.3}$ & 51.3$\pm \scriptstyle{1.6}$ & 59.8$\pm \scriptstyle{0.9}$ & 33.5$\pm \scriptstyle{0.6}$ & 44.2$\pm \scriptstyle{0.5}$ & 59.8$\pm \scriptstyle{0.9}$ & 50.6$\pm \scriptstyle{1.5}$ & 54.7$\pm \scriptstyle{0.7}$ & 40.3$\pm \scriptstyle{1.0}$ \\

\textsc{RAG} & $\Circle$ & $\LEFTcircle$ & 48.6$\pm \scriptstyle{0.7}$ & 57.4$\pm \scriptstyle{1.0}$ & 52.9$\pm \scriptstyle{0.5}$ & 61.4$\pm \scriptstyle{0.9}$ & 34.7$\pm \scriptstyle{0.4}$ & 45.9$\pm \scriptstyle{0.3}$ & 65.2$\pm \scriptstyle{0.4}$ & 55.1$\pm \scriptstyle{1.0}$ & 60.8$\pm \scriptstyle{0.9}$ & 45.7$\pm \scriptstyle{0.7}$ \\

\textsc{A-MEM} & $\CIRCLE$ & $\LEFTcircle$ & 50.3$\pm \scriptstyle{1.2}$ & 59.5$\pm \scriptstyle{0.9}$ & 55.1$\pm \scriptstyle{0.8}$ & 63.4$\pm \scriptstyle{0.6}$ & 37.2$\pm \scriptstyle{0.4}$ & 48.0$\pm \scriptstyle{1.6}$ & 68.4$\pm \scriptstyle{1.3}$ & 57.6$\pm \scriptstyle{0.7}$ & 66.3$\pm \scriptstyle{1.9}$ & 50.8$\pm \scriptstyle{0.9}$ \\

\textsc{MEM1} & $\CIRCLE$ & $\LEFTcircle$ & 53.8$\pm \scriptstyle{0.9}$ & 62.6$\pm \scriptstyle{1.0}$ & 58.4$\pm \scriptstyle{0.7}$ & 66.7$\pm \scriptstyle{0.9}$ & 40.9$\pm \scriptstyle{0.3}$ & 51.5$\pm \scriptstyle{0.5}$ & 66.8$\pm \scriptstyle{0.7}$ & 56.4$\pm \scriptstyle{0.9}$ & 63.9$\pm \scriptstyle{1.8}$ & 48.2$\pm \scriptstyle{1.1}$ \\

\textsc{MemAgent} & $\CIRCLE$ & $\LEFTcircle$ & 52.7$\pm \scriptstyle{1.0}$ & 61.9$\pm \scriptstyle{0.7}$ & 57.6$\pm \scriptstyle{0.6}$ & 65.8$\pm \scriptstyle{0.8}$ & 39.6$\pm \scriptstyle{0.4}$ & 50.8$\pm \scriptstyle{0.7}$ & 70.6$\pm \scriptstyle{0.9}$ & 60.2$\pm \scriptstyle{1.1}$ & 67.4$\pm \scriptstyle{1.0}$ & 51.6$\pm \scriptstyle{0.8}$ \\

\textsc{SAVeR} & $\Circle$ & $\Circle$ & 56.4$\pm \scriptstyle{1.3}$ & 65.3$\pm \scriptstyle{1.0}$ & 61.2$\pm \scriptstyle{0.9}$ & 69.1$\pm \scriptstyle{0.8}$ & 43.8$\pm \scriptstyle{0.5}$ & 54.9$\pm \scriptstyle{0.4}$ & 65.7$\pm \scriptstyle{0.2}$ & 55.9$\pm \scriptstyle{0.8}$ & 61.5$\pm \scriptstyle{1.4}$ & 46.3$\pm \scriptstyle{0.9}$ \\

\textsc{MemGen} & $\Circle$ & $\CIRCLE$ & 55.1$\pm \scriptstyle{0.8}$ & 64.0$\pm \scriptstyle{1.2}$ & 59.7$\pm \scriptstyle{0.8}$ & 68.3$\pm \scriptstyle{0.9}$ & 44.2$\pm \scriptstyle{0.6}$ & 54.7$\pm \scriptstyle{1.6}$ & 71.8$\pm \scriptstyle{0.8}$ & 61.5$\pm \scriptstyle{1.0}$ & 68.9$\pm \scriptstyle{0.9}$ & 53.4$\pm \scriptstyle{0.6}$ \\

\textsc{SeDeM} & $\Circle$ & $\CIRCLE$ & 54.3$\pm \scriptstyle{1.1}$ & 63.1$\pm \scriptstyle{0.8}$ & 59.0$\pm \scriptstyle{0.2}$ & 66.9$\pm \scriptstyle{0.9}$ & 42.5$\pm \scriptstyle{0.7}$ & 52.7$\pm \scriptstyle{0.5}$ & 70.3$\pm \scriptstyle{1.6}$ & 59.3$\pm \scriptstyle{0.7}$ & 69.6$\pm \scriptstyle{0.9}$ & 53.8$\pm \scriptstyle{0.8}$ \\

\textsc{SADA} & $\LEFTcircle$ & $\CIRCLE$ & 56.4$\pm \scriptstyle{0.7}$ & 65.6$\pm \scriptstyle{0.9}$ & 61.7$\pm \scriptstyle{0.5}$ & 69.8$\pm \scriptstyle{0.6}$ & 45.7$\pm \scriptstyle{0.4}$ & 56.2$\pm \scriptstyle{0.3}$ & 72.9$\pm \scriptstyle{0.9}$ & 62.4$\pm \scriptstyle{1.8}$ & 70.8$\pm \scriptstyle{0.3}$ & 54.8$\pm \scriptstyle{0.7}$ \\

\textsc{ARMT} & $\LEFTcircle$ & $\CIRCLE$ & 54.6$\pm \scriptstyle{0.5}$ & 62.5$\pm \scriptstyle{1.1}$ & 57.9$\pm \scriptstyle{1.0}$ & 66.7$\pm \scriptstyle{0.8}$ & 41.5$\pm \scriptstyle{0.5}$ & 51.8$\pm \scriptstyle{0.9}$ & 71.6$\pm \scriptstyle{1.0}$ & 60.7$\pm \scriptstyle{1.2}$ & 68.9$\pm \scriptstyle{0.7}$ & 52.4$\pm \scriptstyle{1.6}$ \\ \midrule[0.8pt]

\textsc{Pesto} & $\CIRCLE$ & $\CIRCLE$ & \textbf{60.1}$\pm \scriptstyle{0.6}$ & \textbf{68.8}$\pm \scriptstyle{0.7}$ & \textbf{65.2}$\pm \scriptstyle{0.5}$ & \textbf{73.5}$\pm \scriptstyle{0.6}$ & \textbf{48.9}$\pm \scriptstyle{0.2}$ & \textbf{60.4}$\pm \scriptstyle{0.4}$ & \textbf{77.6}$\pm \scriptstyle{0.7}$ & \textbf{66.9}$\pm \scriptstyle{0.8}$ & \textbf{76.1}$\pm \scriptstyle{0.7}$ & \textbf{59.8}$\pm \scriptstyle{0.6}$ \\ \midrule[0.8pt]

\rowcolor[gray]{0.92} \multicolumn{13}{c}{\textit{Qwen3.8-27B}} \\

\textsc{Full} & $\Circle$ & $\Circle$ & 50.7$\pm \scriptstyle{1.3}$ & 59.8$\pm \scriptstyle{0.9}$ & 55.6$\pm \scriptstyle{1.1}$ & 63.9$\pm \scriptstyle{0.8}$ & 41.2$\pm \scriptstyle{0.6}$ & 51.4$\pm \scriptstyle{0.8}$ & 65.8$\pm \scriptstyle{1.2}$ & 55.7$\pm \scriptstyle{0.9}$ & 60.4$\pm \scriptstyle{1.1}$ & 44.8$\pm \scriptstyle{0.8}$ \\

\textsc{Window} & $\Circle$ & $\Circle$ & 45.3$\pm \scriptstyle{1.7}$ & 54.6$\pm \scriptstyle{1.5}$ & 49.1$\pm \scriptstyle{1.3}$ & 57.7$\pm \scriptstyle{1.1}$ & 33.6$\pm \scriptstyle{0.9}$ & 44.2$\pm \scriptstyle{1.0}$ & 41.2$\pm \scriptstyle{1.4}$ & 35.9$\pm \scriptstyle{1.3}$ & 39.7$\pm \scriptstyle{1.4}$ & 29.6$\pm \scriptstyle{1.2}$ \\

\textsc{Sum} & $\CIRCLE$ & $\LEFTcircle$ & 48.9$\pm \scriptstyle{1.1}$ & 58.2$\pm \scriptstyle{1.6}$ & 53.8$\pm \scriptstyle{0.9}$ & 62.4$\pm \scriptstyle{1.2}$ & 38.7$\pm \scriptstyle{0.5}$ & 49.3$\pm \scriptstyle{0.9}$ & 62.7$\pm \scriptstyle{1.1}$ & 53.4$\pm \scriptstyle{1.4}$ & 57.8$\pm \scriptstyle{0.9}$ & 42.1$\pm \scriptstyle{1.3}$ \\

\textsc{RAG} & $\Circle$ & $\LEFTcircle$ & 50.1$\pm \scriptstyle{0.8}$ & 59.1$\pm \scriptstyle{1.2}$ & 55.2$\pm \scriptstyle{0.7}$ & 63.5$\pm \scriptstyle{1.0}$ & 40.4$\pm \scriptstyle{0.4}$ & 50.8$\pm \scriptstyle{0.7}$ & 68.6$\pm \scriptstyle{0.8}$ & 58.3$\pm \scriptstyle{1.1}$ & 64.9$\pm \scriptstyle{1.0}$ & 48.5$\pm \scriptstyle{0.7}$ \\

\textsc{A-MEM} & $\CIRCLE$ & $\LEFTcircle$ & 52.4$\pm \scriptstyle{1.5}$ & 61.5$\pm \scriptstyle{1.0}$ & 57.8$\pm \scriptstyle{1.2}$ & 66.0$\pm \scriptstyle{0.9}$ & 43.3$\pm \scriptstyle{0.7}$ & 53.6$\pm \scriptstyle{0.8}$ & 72.1$\pm \scriptstyle{1.3}$ & 61.8$\pm \scriptstyle{0.7}$ & 70.6$\pm \scriptstyle{1.2}$ & 54.2$\pm \scriptstyle{1.0}$ \\

\textsc{MEM1} & $\CIRCLE$ & $\LEFTcircle$ & 56.2$\pm \scriptstyle{1.0}$ & 65.0$\pm \scriptstyle{1.4}$ & 60.7$\pm \scriptstyle{1.0}$ & 69.2$\pm \scriptstyle{1.3}$ & 47.0$\pm \scriptstyle{0.6}$ & 57.4$\pm \scriptstyle{0.9}$ & 70.3$\pm \scriptstyle{0.7}$ & 59.6$\pm \scriptstyle{1.2}$ & 67.8$\pm \scriptstyle{0.8}$ & 51.1$\pm \scriptstyle{1.4}$ \\

\textsc{MemAgent} & $\CIRCLE$ & $\LEFTcircle$ & 54.8$\pm \scriptstyle{1.2}$ & 63.9$\pm \scriptstyle{0.8}$ & 59.4$\pm \scriptstyle{0.8}$ & 67.8$\pm \scriptstyle{1.1}$ & 45.9$\pm \scriptstyle{0.8}$ & 56.7$\pm \scriptstyle{1.0}$ & 74.8$\pm \scriptstyle{1.0}$ & 64.1$\pm \scriptstyle{1.4}$ & 71.9$\pm \scriptstyle{1.3}$ & 55.3$\pm \scriptstyle{0.9}$ \\

\textsc{SAVeR} & $\Circle$ & $\Circle$ & 58.9$\pm \scriptstyle{1.6}$ & 67.8$\pm \scriptstyle{1.2}$ & 64.1$\pm \scriptstyle{1.4}$ & 72.0$\pm \scriptstyle{1.0}$ & 49.3$\pm \scriptstyle{0.9}$ & 60.0$\pm \scriptstyle{0.6}$ & 69.4$\pm \scriptstyle{1.5}$ & 58.9$\pm \scriptstyle{1.0}$ & 65.7$\pm \scriptstyle{1.4}$ & 49.2$\pm \scriptstyle{1.1}$ \\

\textsc{MemGen} & $\Circle$ & $\CIRCLE$ & 59.2$\pm \scriptstyle{1.1}$ & 67.5$\pm \scriptstyle{1.5}$ & 62.4$\pm \scriptstyle{1.2}$ & 70.8$\pm \scriptstyle{0.7}$ & 49.8$\pm \scriptstyle{0.4}$ & 60.1$\pm \scriptstyle{0.8}$ & 75.2$\pm \scriptstyle{0.9}$ & 65.6$\pm \scriptstyle{1.3}$ & 73.4$\pm \scriptstyle{0.7}$ & 57.0$\pm \scriptstyle{1.2}$ \\

\textsc{SeDeM} & $\Circle$ & $\CIRCLE$ & 58.4$\pm \scriptstyle{1.4}$ & 67.1$\pm \scriptstyle{1.0}$ & 61.8$\pm \scriptstyle{0.7}$ & 68.8$\pm \scriptstyle{1.4}$ & 48.5$\pm \scriptstyle{0.7}$ & 58.7$\pm \scriptstyle{0.9}$ & 74.4$\pm \scriptstyle{1.3}$ & 66.1$\pm \scriptstyle{0.8}$ & 73.5$\pm \scriptstyle{1.1}$ & 57.3$\pm \scriptstyle{0.8}$ \\

\textsc{SADA} & $\LEFTcircle$ & $\CIRCLE$ & 60.4$\pm \scriptstyle{0.9}$ & 66.7$\pm \scriptstyle{1.1}$ & 63.2$\pm \scriptstyle{1.0}$ & 71.5$\pm \scriptstyle{0.9}$ & 51.8$\pm \scriptstyle{0.5}$ & 61.3$\pm \scriptstyle{0.6}$ & 76.7$\pm \scriptstyle{1.1}$ & 66.8$\pm \scriptstyle{0.7}$ & 75.6$\pm \scriptstyle{0.9}$ & 58.4$\pm \scriptstyle{1.0}$ \\

\textsc{ARMT} & $\LEFTcircle$ & $\CIRCLE$ & 58.6$\pm \scriptstyle{1.5}$ & 66.0$\pm \scriptstyle{1.8}$ & 61.2$\pm \scriptstyle{1.5}$ & 69.5$\pm \scriptstyle{1.2}$ & 47.6$\pm \scriptstyle{1.0}$ & 57.9$\pm \scriptstyle{1.1}$ & 75.9$\pm \scriptstyle{1.4}$ & 65.1$\pm \scriptstyle{1.5}$ & 73.8$\pm \scriptstyle{1.2}$ & 56.9$\pm \scriptstyle{1.4}$ \\
\midrule[0.8pt]

\textsc{Pesto} & $\CIRCLE$ & $\CIRCLE$ & \textbf{63.6}$\pm \scriptstyle{0.8}$ & \textbf{72.2}$\pm \scriptstyle{0.7}$ & \textbf{68.3}$\pm \scriptstyle{0.9}$ & \textbf{76.3}$\pm \scriptstyle{0.8}$ & \textbf{54.9}$\pm \scriptstyle{0.3}$ & \textbf{65.3}$\pm \scriptstyle{0.5}$ & \textbf{81.9}$\pm \scriptstyle{0.6}$ & \textbf{70.7}$\pm \scriptstyle{0.7}$ & \textbf{80.4}$\pm \scriptstyle{0.6}$ & \textbf{63.4}$\pm \scriptstyle{0.7}$ \\

\bottomrule[1.2pt]
\end{tabular}}
\caption{Performance across tasks and backbones. Best results are in \textbf{bold}. For \textit{Memory Update}, $\Circle$ denotes no persistent update, while $\LEFTcircle$ and $\CIRCLE$ denote memory-independent and memory-conditioned evidence aggregation. For \textit{Memory Access}, $\Circle$, $\LEFTcircle$, and $\CIRCLE$ denote no dedicated access, text-based access, and latent or parameter-based access.}
\label{overall_performance}
\end{table*}

\section{Evaluation}

\subsection{Experimental Setup}

\paragraph{Datasets}
We evaluate our method on benchmarks across two complementary long-horizon reasoning settings. For \textbf{Multi-Hop Question Answering}, we use HotpotQA \citep{yang2018hotpotqa}, 2WikiMHQA \citep{ho2020constructing}, and MuSiQue \citep{trivedi2022musique}, which require integrating evidence across documents. For \textbf{Long-Term Conversational Memory}, we use LongMemEval-S~\citep{wu2025longmemeval} and LoCoMo~\citep{maharana2024evaluating}, which assess information retention and integration across extended interactions involving temporal dependencies and evolving knowledge.

\paragraph{Baselines}
We compare our method against three categories of baselines: context management, text-based memory and reasoning, and latent and parametric memory. \textsc{Full} retains the complete interaction history, \textsc{Window} keeps only recent context, \textsc{Sum} summarizes past interactions, and \textsc{RAG} retrieves relevant observations and reasoning segments. \textsc{A-MEM} \citep{xu2025mem} organizes memories through dynamically linked notes, \textsc{MEM1} \citep{zhou2026mem1} consolidates information into compact working memory, \textsc{MemAgent} \citep{yu2026memagent} iteratively updates textual memory across input segments, and \textsc{SAVeR} \citep{yuan2026verify} audits and repairs candidate reasoning steps before commitment. \textsc{MemGen} \citep{zhang2026memgen} generates latent memories conditioned on the current reasoning state, \textsc{SeDeM} \citep{haghifam2026sedem} selectively decompresses query-relevant hidden-state memories, \textsc{SADA} \citep{gao-etal-2026-sada} maps context to temporary adapter weights via state-aligned distillation, and \textsc{ARMT} \citep{rodkin-etal-2026-beyond} propagates information across segments through recurrent associative memory.

\begin{table*}[t]
\centering
\renewcommand\arraystretch{0.96}
\resizebox{1.0\textwidth}{!}{
\begin{tabular}{c|cccc|cccc|cccc|cccc} 
\toprule[1.2pt]
\multirow{2}{*}{\multirowcell{2}{\centering\textbf{Methods}}} & \multicolumn{4}{c|}{\centering\textbf{HotpotQA}} & \multicolumn{4}{c|}{\centering\textbf{2WikiMHQA}} & \multicolumn{4}{c|}{\centering\textbf{MuSiQue}} & \multicolumn{4}{c}{\centering\textbf{LongMemEval-S}}  \\ \cmidrule[0.5pt](l{1pt}r{0pt}){2-17}

& \textit{CA} $\uparrow$ & \textit{AnCC} $\uparrow$ & \textit{CCR} $\uparrow$ & \textit{ICR} $\uparrow$ & \textit{CA} $\uparrow$ & \textit{AnCC} $\uparrow$ & \textit{CCR} $\uparrow$ & \textit{ICR} $\uparrow$ & \textit{CA} $\uparrow$ & \textit{AnCC} $\uparrow$ & \textit{CCR} $\uparrow$ & \textit{ICR} $\uparrow$ & \textit{CA} $\uparrow$ & \textit{AnCC} $\uparrow$ & \textit{CCR} $\uparrow$ & \textit{ICR} $\uparrow$  \\ \cmidrule[0.8pt](l{1pt}r{0pt}){1-17}

\textsc{Full} & 56.2 & 78.4 & 81.9 & 14.9 & 61.0 & 79.6 & 83.5 & 16.1 & 47.8 & 75.2 & 78.6 & 11.8 & 72.2 & 82.7 & 84.8 & 10.3 \\

\textsc{Window} & 49.5 & 73.1 & 78.2 & 11.4 & 54.4 & 74.8 & 80.0 & 12.7 & 39.2 & 69.4 & 75.1 & 9.2 & 47.9 & 70.2 & 77.0 & 7.5 \\

\textsc{Sum} & 53.8 & 76.8 & 80.4 & 13.6 & 58.7 & 78.2 & 82.1 & 14.1 & 44.7 & 73.8 & 77.9 & 10.6 & 68.5 & 80.4 & 83.0 & 9.3 \\

\textsc{RAG} & 55.6 & 79.2 & 82.6 & 16.7 & 60.4 & 80.5 & 84.0 & 15.9 & 46.5 & 76.1 & 80.2 & 13.6 & 74.5 & 84.1 & 86.8 & 12.8 \\

\textsc{A-MEM} & 57.4 & 81.6 & 84.9 & 15.6 & 62.7 & 83.1 & 86.0 & 16.3 & 49.0 & 79.5 & 83.1 & 13.2 & 77.0 & 86.7 & 89.1 & 15.2 \\

\textsc{MEM1} & 60.1 & 84.8 & 87.3 & 17.5 & 65.0 & 86.0 & 88.4 & 17.9 & 52.2 & 83.3 & 86.1 & 14.0 & 75.6 & 86.1 & 88.4 & 13.6 \\

\textsc{MemAgent} & 59.2 & 83.7 & 86.8 & 16.0 & 64.0 & 85.2 & 87.9 & 17.3 & 51.0 & 82.4 & 85.6 & 13.2 & 79.2 & 88.5 & 90.3 & 14.3 \\

\textsc{SAVeR} & 63.1 & 83.9 & 87.4 & 19.6 & 68.0 & 85.1 & 88.6 & 20.2 & 55.2 & 83.5 & 86.9 & 17.4 & 76.0 & 84.4 & 87.6 & 15.7 \\

\textsc{MemGen} & 62.0 & 86.1 & 88.1 & 18.8 & 66.2 & 87.4 & 89.2 & 17.2 & 54.1 & 85.8 & 87.9 & 16.3 & 80.3 & 89.7 & 90.8 & 15.0 \\

\textsc{SeDeM} & 61.7 & 84.7 & 87.8 & 16.9 & 66.5 & 84.8 & 88.6 & 18.4 & 52.9 & 84.4 & 85.9 & 14.5 & 80.7 & 89.2 & 89.5 & 16.2 \\

\textsc{SADA} & 63.5 & 87.5 & 88.9 & 18.4 & 67.4 & 87.2 & 89.0 & 19.9 & 56.8 & 87.0 & 87.4 & 18.7 & 81.7 & 90.1 & 91.1 & 16.5 \\

\textsc{ARMT} & 62.4 & 86.3 & 87.8 & 16.7 & 65.7 & 85.9 & 87.8 & 15.3 & 53.5 & 83.6 & 86.2 & 14.8 & 80.4 & 88.3 & 90.8 & 14.4 \\ \midrule[0.8pt]

\cellcolor{faithcolor!90}\textsc{Pesto} & \cellcolor{faithcolor!90}\textbf{67.1} & \cellcolor{faithcolor!90}\textbf{94.6} & \cellcolor{faithcolor!90}\textbf{94.2} & \cellcolor{faithcolor!90}\textbf{21.2} & \cellcolor{faithcolor!90}\textbf{71.5} & \cellcolor{faithcolor!90}\textbf{95.2} & \cellcolor{faithcolor!90}\textbf{94.8} & \cellcolor{faithcolor!90}\textbf{23.8} & \cellcolor{faithcolor!90}\textbf{59.1} & \cellcolor{faithcolor!90}\textbf{94.1} & \cellcolor{faithcolor!90}\textbf{93.7} & \cellcolor{faithcolor!90}\textbf{20.4} & \cellcolor{faithcolor!90}\textbf{85.1} & \cellcolor{faithcolor!90}\textbf{96.0} & \cellcolor{faithcolor!90}\textbf{95.8} & \cellcolor{faithcolor!90}\textbf{17.1} \\

\bottomrule[1.2pt]
\end{tabular}}
\caption{Evaluation of answer faithfulness under Qwen3.8-27B, focusing on the reasoning-answer consistency, correct-conclusion retention, and correction of incorrect conclusions. Best results are in \textbf{bold}.}
\label{answer_faithfulness}
\end{table*}

\begin{figure*}[t]
\centerline{\includegraphics[width=1.0\textwidth, trim=0 0 0 0,clip]{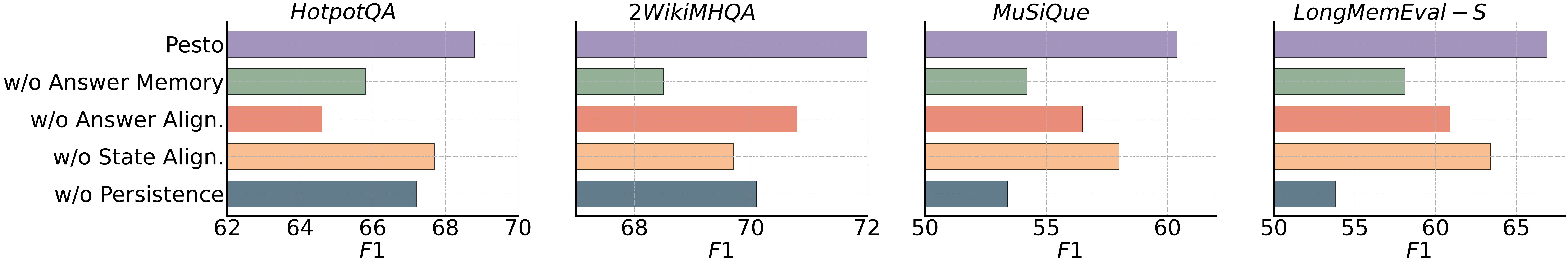}}
\caption{Ablation studies across different benchmarks on the LLaMA-3.1-70B backbone.}
\label{ablation}
\vspace{-6pt}
\end{figure*}

\paragraph{Evaluation Metrics}
For the \textbf{Task Performance}, we report EM and F1 on HotpotQA, 2WikiMHQA, and MuSiQue, and accuracy (Acc.) and F1 on LongMemEval-S and LoCoMo. For the \textbf{Answer Faithfulness}, we evaluate whether final answers reflect the conclusions reached during reasoning, which answer correctness alone cannot establish. We report four complementary metrics: (\romannumeral1) \textit{Conclusion Accuracy} (CA), the proportion of correct pre-answer conclusions; (\romannumeral2) \textit{Answer--Conclusion Consistency} (AnCC), the proportion of final answers consistent with their corresponding pre-answer conclusions; (\romannumeral3) \textit{Correct-Conclusion Retention} (CCR), the proportion of correct final answers given a correct pre-answer conclusion; and (\romannumeral4) \textit{Incorrect-Conclusion Correction Rate} (ICR), final-answer accuracy given an incorrect conclusion explicitly stated during reasoning.

\paragraph{Implementation Details}
We conduct experiments on LLaMA-3.1-70B~\citep{touvron2023llama} and Qwen3.8-27B~\citep{qwen38}. \textsc{Pesto} and the trainable baselines share 3,000 training tasks disjoint from evaluation data. With the backbone frozen, we train \textsc{Pesto} using AdamW for two epochs per stage with an effective batch size of 64 and learning rates of $10^{-4}$ and $10^{-5}$. We use $m=32$ memory slots of dimension $d=512$ and update memory every $K=128$ reasoning tokens. We set the maximum continuation length to $K_{\mathrm f}=32$, the state-alignment weight to $\lambda=1.0$, and the masking probability to $\beta=0.5$. We average results over three independent runs with different seeds. Further details are in Appendix~\ref{training_details}.

\subsection{Main Results}
We provide the overall performance across five benchmarks and two backbones in Table~\ref{overall_performance}. \textsc{Pesto} consistently outperforms all baselines, demonstrating the effectiveness of persistent reasoning-state integration. On multi-hop QA, preserving intermediate reasoning states facilitates evidence integration across steps. The gains are more pronounced on long-term conversational memory benchmarks, highlighting the importance of preserving accumulated reasoning over extended interactions. We further evaluate answer faithfulness in Table~\ref{answer_faithfulness}. \textsc{Pesto} achieves the best results, with particularly strong gains in answer--conclusion consistency and correct-conclusion retention. These gains over reasoning-verification and state-distillation baselines demonstrate more reliable transfer of reasoning states into answer generation. \textsc{Pesto} also achieves higher correction rates for incorrect explicit conclusions, suggesting that improved consistency does not compromise error correction.

\begin{table}[t]
\centering
\renewcommand{\arraystretch}{0.95}
\resizebox{0.48\textwidth}{!}{
\begin{tabular}{cccccc}
\toprule[1.2pt]
\multirow{4}{*}{\textbf{Methods}}
& \multicolumn{5}{c}{\textbf{LLaMA-3.1-70B}} \\ \cmidrule[0.5pt](lr){2-6}
& \makecell{\textit{Avg.} \\ \textit{Latency} $\downarrow$} & \makecell{\textit{LLM} \\ \textit{Calls} $\downarrow$} & \makecell{\textit{Tokens} $\downarrow$} & \makecell{\textit{Train} \\ \textit{Cost} $\downarrow$} & \makecell{\textit{Peak} \\ \textit{Memory} $\downarrow$}  \\ \midrule[0.8pt]

\textsc{Full} & 8.62 & 1.00 & 11.8 & -- & 151.4  \\
\textsc{Window} & 4.91 & 1.00 & 6.1 & -- & 146.8  \\
\textsc{Sum} & 6.73 & 1.84 & 8.0 & -- & 147.5  \\
\textsc{RAG} & 5.44 & 1.00 & 6.9 & -- & 147.2  \\
\textsc{A-MEM} & 6.08 & 1.13 & 7.4 & -- & 148.1  \\
\textsc{MEM1} & 5.76 & 1.00 & 7.0 & 38.6 & 149.6  \\
\textsc{MemAgent} & 7.89 & 2.46 & 9.3 & 54.8 & 150.2  \\
\textsc{SAVeR} & 10.37 & 2.91 & 13.5 & -- & 148.7  \\
\textsc{MemGen} & 6.41 & 1.28 & 7.6 & 47.3 & 150.8  \\
\textsc{SeDeM} & 6.19 & 1.00 & 7.2 & 49.6 & 148.7 \\
\textsc{SADA} & 7.85 & 1.00 & 8.8 & 57.3 & 152.9 \\
\textsc{ARMT} & 8.74 & 1.00 & 10.4 & 44.1 & 150.3 \\
\midrule[0.8pt]
\cellcolor{locomocolor!90}\textsc{Pesto} & \cellcolor{locomocolor!90}9.14 & \cellcolor{locomocolor!90}1.00 & \cellcolor{locomocolor!90}11.6 & \cellcolor{locomocolor!90}42.7 & \cellcolor{locomocolor!90}153.6  \\

\bottomrule[1.2pt]
\end{tabular}}
\caption{Inference efficiency and computational overhead on the HotpotQA benchmark.}
\label{efficiency}
\vspace{-8pt}
\end{table}

\begin{figure*}[t]
\centerline{\includegraphics[width=1.0\textwidth, trim=0 0 0 0,clip]{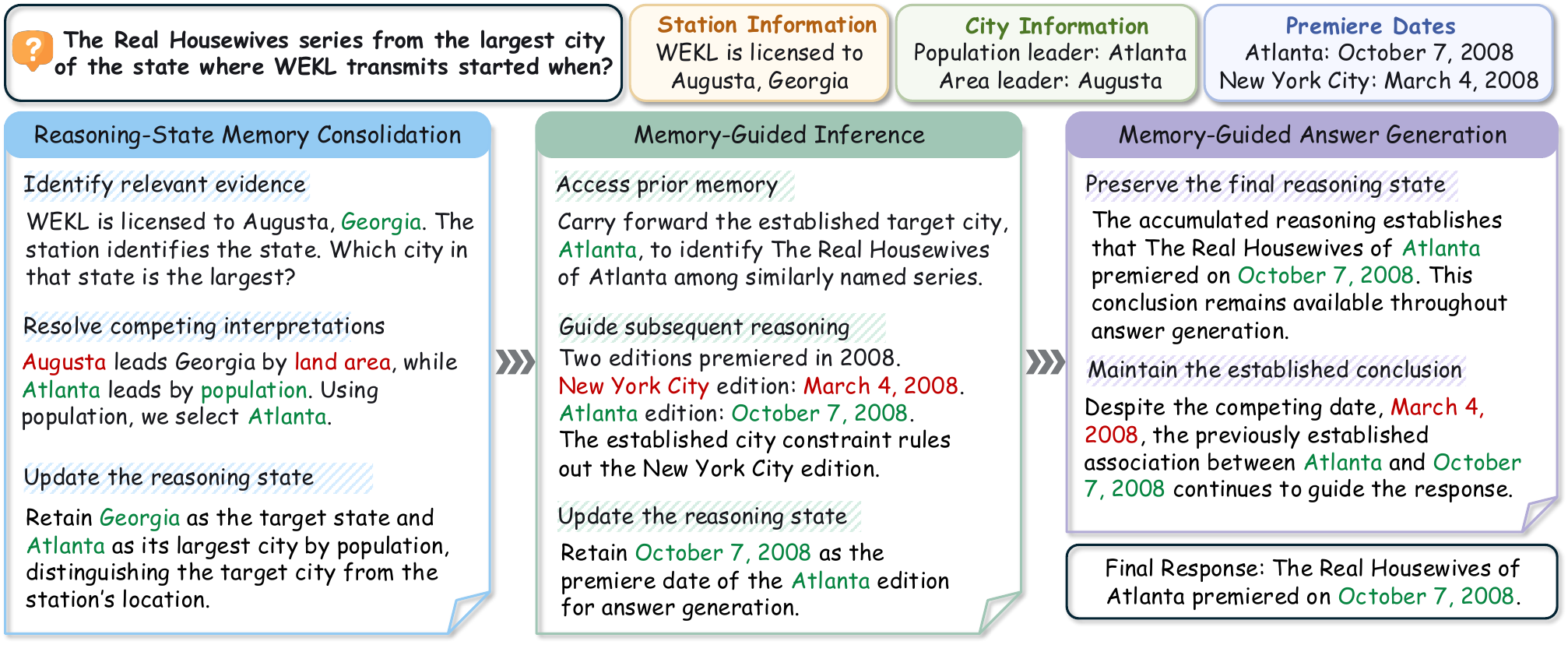}}
\caption{A case study on reasoning-state continuity in long-horizon LLM agents using a multi-hop question from MuSiQue. The agent must distinguish \textcolor{casegreen}{Atlanta} from \textcolor{casered}{Augusta} and identify the corresponding premiere date among similarly named television series. \textsc{Pesto} consolidates the intermediate judgment that \textcolor{casegreen}{Atlanta is Georgia's most populous city} and thereby associates the Atlanta edition with \textcolor{casegreen}{October 7, 2008}. This association guides answer generation despite the competing date of \textcolor{casered}{March 4, 2008}, yielding an answer consistent with that conclusion.}
\label{case_study}
\end{figure*}

\begin{figure}[t]
\centering
\subfloat{
    \includegraphics[width=0.23\textwidth, trim= 5 5 5 5,clip]{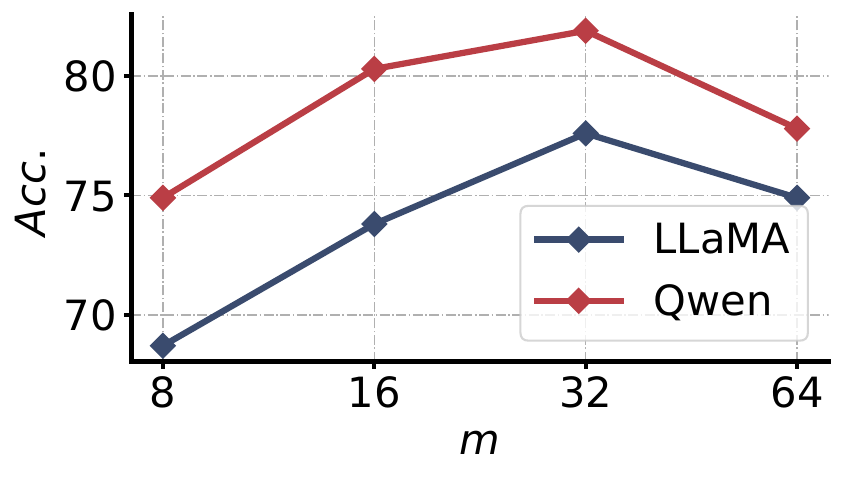}}
\subfloat{
    \includegraphics[width=0.23\textwidth, trim=5 5 5 5,clip]{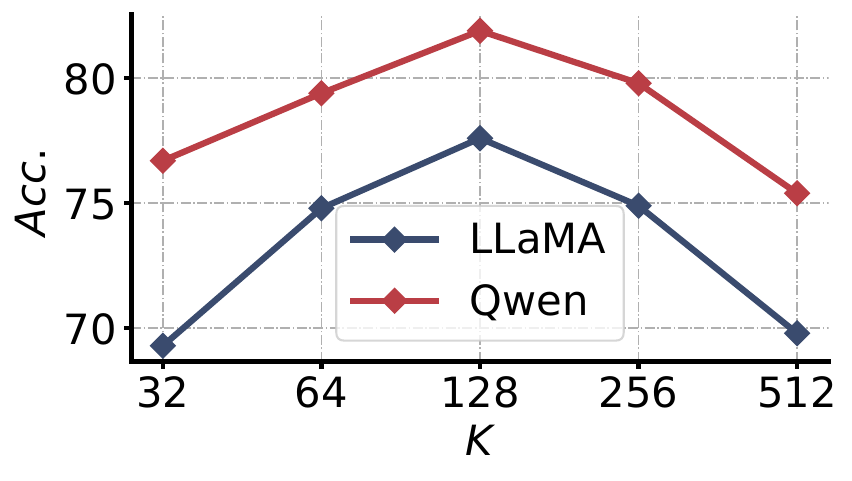}}
\vspace{5pt}
\subfloat{
    \includegraphics[width=0.23\textwidth, trim=5 5 5 5,clip]{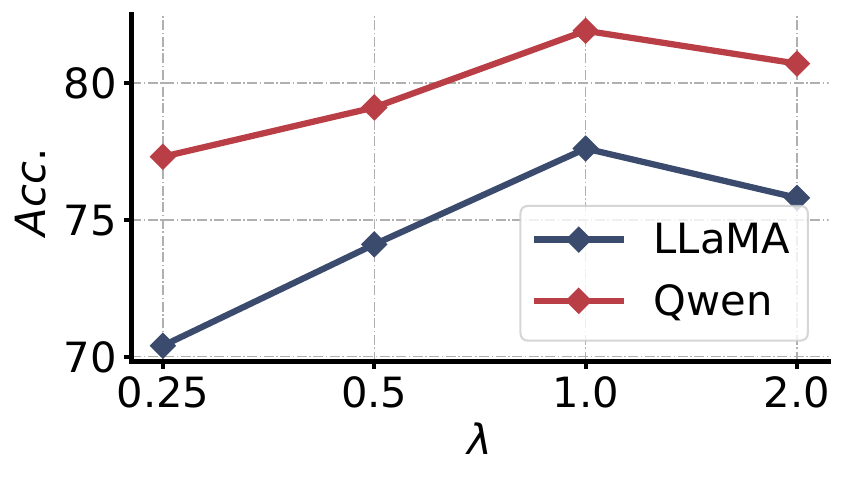}}
\subfloat{
    \includegraphics[width=0.23\textwidth, trim= 5 5 5 5,clip]{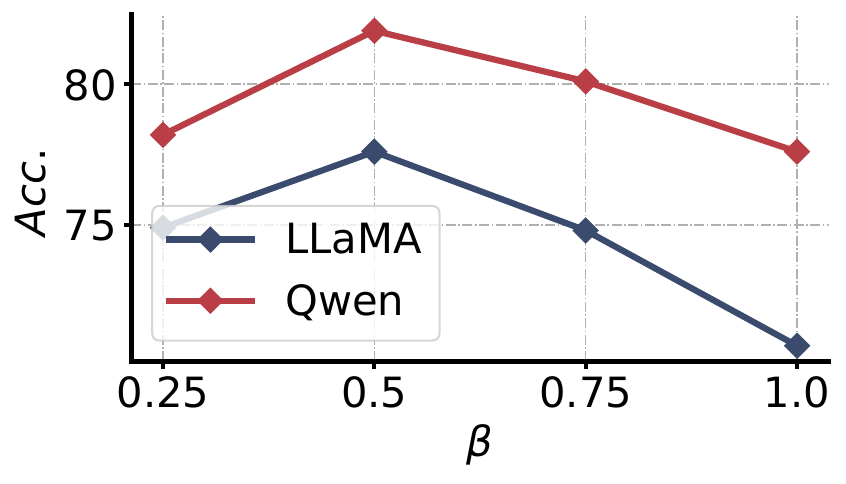}}
\caption{Hyperparameter analysis on LongMemEval-S benchmark under different backbones.}
\label{hyper}
\end{figure}

\subsection{Ablation Studies}
Figure~\ref{ablation} shows that removing any component degrades performance, confirming their complementary roles. The effects are task-dependent: answer alignment is most critical on HotpotQA, answer-time memory on 2WikiMHQA, while MuSiQue relies more on cross-round persistence and answer-time memory. On LongMemEval-S, removing persistence causes the largest drop, underscoring the need to retain accumulated reasoning states over long interaction histories. State alignment yields smaller but consistent gains across tasks, serving mainly as a stabilizing auxiliary objective.

\subsection{Efficiency and Computational Overhead}
As illustrated in Table~\ref{efficiency}, we compare the inference efficiency and computational overhead on HotpotQA. \textsc{Pesto} maintains the same LLM call pattern and a similar token budget as \textsc{Full}, while introducing moderate latency and memory overhead from persistent-memory read and write operations. Its two-stage distillation adds training cost, but remains comparable to other trainable memory methods. Besides, \textsc{Pesto} avoids the repeated model calls required by several multi-stage baselines. Similar trends across both backbones suggest that these additional costs remain stable across different underlying models.

\subsection{Hyperparameter Sensitivity Analysis}
We conduct hyperparameter analysis of the memory size $m$, update window $K$, state-alignment weight $\lambda$, and masking probability $\beta$ in Figure~\ref{hyper}. Performance varies smoothly across settings and peaks near the default configuration for both backbones. The two models exhibit different sensitivity patterns, while remaining relatively stable under moderate perturbations. These results suggest that \textsc{Pesto} remains robust across a reasonable range of hyperparameter settings.

\subsection{Case Studies and Discussions}
We present a representative case study to illustrate how \textsc{Pesto} maintains reasoning-state continuity across reasoning and answer generation. As shown in Figure~\ref{case_study}, the agent must distinguish the station's location from the target city when interpreting subsequent evidence. \textsc{Pesto} consolidates this distinction into its evolving reasoning state, allowing the established city constraint to guide the identification of the relevant television series and its premiere date. During answer generation, the accumulated reasoning state guides the response despite competing evidence, yielding a final answer consistent with the established conclusion.

\section{Conclusion}
In this work, we identified reasoning-state discontinuity as an overlooked challenge in long-horizon LLM agents. We proposed \textsc{Pesto}, a latent memory framework that consolidates reasoning states across interaction rounds and integrates them into subsequent reasoning and final-answer generation. By combining gated memory updates, memory-guided attention, and two-stage self-distillation, \textsc{Pesto} preserves accumulated reasoning and improves reasoning-to-answer consistency. Experiments across multiple benchmarks show superiority over strong baselines.

\newpage

\section{Limitations}
This work has several limitations worth noting. \textsc{Pesto} introduces modest additional computation and memory overhead through persistent-state updates and memory-guided attention; although the backbone remains frozen and the added modules are lightweight, the overall cost is still higher than standard single-pass inference. In addition, the current framework uses fixed memory capacity and update schedules across interactions, which may not fully reflect variations in reasoning complexity and state dynamics. Future work will explore adaptive memory mechanisms that dynamically adjust memory allocation and update frequency according to the evolving reasoning process, enabling a better balance between long-horizon reliability and computational efficiency.

\section*{Ethical Considerations}
This work aims to improve the reliability of long-horizon LLM agents by preserving reasoning information across interaction rounds. All experiments use publicly available benchmarks, with no additional collection of personal or sensitive data, and all models and datasets are used in accordance with their intended purposes and licenses. Although \textsc{Pesto} improves reasoning-state continuity and answer faithfulness, it does not guarantee correctness in high-stakes settings. Biases or errors in the underlying LLM may also propagate through persistent memory and affect subsequent reasoning. Appropriate validation and human oversight therefore remain necessary for real-world deployment.

\section*{GenAI Usage Disclosure}
This work is entirely original and was conducted by the authors. Generative AI tools were not used to produce any content of the work; they were used solely to assist with language refinement and improve clarity and quality of the text.

\section*{Acknowledgments}
This work was supported by the UGC General Research Fund no. 17209822, UGC Theme-based Research Scheme T45-701/22-R, and the Innovation and Technology Commission Fund no. ITS/383/23FP from Hong Kong.



\bibliography{reference}

@inproceedings{zhao2026amabench,
title={{AMA}-Bench: Evaluating Long-Horizon Memory for Agentic Applications},
author={Yujie Zhao and Boqin Yuan and Junbo Huang and Haocheng Yuan and Zhongming Yu and Haozhou Xu and Lanxiang Hu and Abhilash Shankarampeta and Zimeng Huang and Wentao Ni and Yuandong Tian and Jishen Zhao},
booktitle={Forty-third International Conference on Machine Learning},
year={2026},
url={https://openreview.net/forum?id=GfQI92bpC1}
}

@inproceedings{ma2026can,
title={Can {LLM} Agents Stick to the Script? A Benchmark for Long-Horizon Consistency in Interactive Narratives},
author={Yingpeng Ma and Jianhao Yan and Bei Shi and Ka Hou Kam and Runnan Wang and Xuebo Liu and Yulong Chen and Yue Zhang and Derek F. Wong},
booktitle={Forty-third International Conference on Machine Learning},
year={2026},
url={https://openreview.net/forum?id=JoJUWsQBp0}
}

@inproceedings{uddin-etal-2026-recall,
    title = "From Recall to Forgetting: Benchmarking Long-Term Memory for Personalized Agents",
    author = "Uddin, Md Nayem  and
      Shubham, Kumar  and
      Blanco, Eduardo  and
      Baral, Chitta  and
      Wang, Gengyu",
    booktitle = "Findings of the {A}ssociation for {C}omputational {L}inguistics: {ACL} 2026",
    month = jul,
    year = "2026",
    address = "San Diego, California, United States",
    publisher = "Association for Computational Linguistics",
    url = "https://aclanthology.org/2026.findings-acl.1337/",
    doi = "10.18653/v1/2026.findings-acl.1337",
    pages = "26814--26841",
    ISBN = "979-8-89176-395-1"
}

@inproceedings{zheng-etal-2026-pilot,
    title = "{PILOT}: Planning via Internalized Latent Optimization Trajectories for Large Language Models",
    author = "Zheng, Haoyu  and
      Zhu, Yun  and
      Yuan, Yuqian  and
      Yuan, Bo  and
      Zhang, Wenqiao  and
      Tang, Siliang  and
      Xiao, Jun",
    booktitle = "Proceedings of the 64th Annual Meeting of the {A}ssociation for {C}omputational {L}inguistics (Volume 1: Long Papers)",
    month = jul,
    year = "2026",
    address = "San Diego, California, United States",
    publisher = "Association for Computational Linguistics",
    url = "https://aclanthology.org/2026.acl-long.236/",
    doi = "10.18653/v1/2026.acl-long.236",
    pages = "5204--5222",
    ISBN = "979-8-89176-390-6"
}

@inproceedings{qian-etal-2026-memobrain,
    title = "{M}emo{B}rain: Executive Memory as an Agentic Brain for Reasoning",
    author = "Qian, Hongjin  and
      Cao, Zhao  and
      Liu, Zheng",
    booktitle = "Findings of the {A}ssociation for {C}omputational {L}inguistics: {ACL} 2026",
    month = jul,
    year = "2026",
    address = "San Diego, California, United States",
    publisher = "Association for Computational Linguistics",
    url = "https://aclanthology.org/2026.findings-acl.127/",
    doi = "10.18653/v1/2026.findings-acl.127",
    pages = "2646--2662",
    ISBN = "979-8-89176-395-1"
}

@inproceedings{wan-etal-2026-compass,
    title = "{COMPASS}: Enhancing Agent Long-Horizon Reasoning with Evolving Context",
    author = "Wan, Guangya  and
      Ling, Mingyang  and
      Ren, Xiaoqi  and
      Han, Rujun  and
      Li, Sheng  and
      Zhang, Zizhao",
    booktitle = "Proceedings of the 64th Annual Meeting of the {A}ssociation for {C}omputational {L}inguistics (Volume 1: Long Papers)",
    month = jul,
    year = "2026",
    address = "San Diego, California, United States",
    publisher = "Association for Computational Linguistics",
    url = "https://aclanthology.org/2026.acl-long.152/",
    doi = "10.18653/v1/2026.acl-long.152",
    pages = "3360--3380",
    ISBN = "979-8-89176-390-6"
}

@inproceedings{yu-etal-2026-agentic,
    title = "Agentic Memory: Learning Unified Long-Term and Short-Term Memory Management for Large Language Model Agents",
    author = "Yu, Yi  and
      Yao, Liuyi  and
      Xie, Yuexiang  and
      Tan, Qingquan  and
      Feng, Jiaqi  and
      Li, Yaliang  and
      Wu, Libing",
    booktitle = "Proceedings of the 64th Annual Meeting of the {A}ssociation for {C}omputational {L}inguistics (Volume 1: Long Papers)",
    month = jul,
    year = "2026",
    address = "San Diego, California, United States",
    publisher = "Association for Computational Linguistics",
    url = "https://aclanthology.org/2026.acl-long.981/",
    doi = "10.18653/v1/2026.acl-long.981",
    pages = "21457--21483",
    ISBN = "979-8-89176-390-6"
}

@inproceedings{yan-etal-2026-memory,
    title = "Memory-R1: Enhancing Large Language Model Agents to Manage and Utilize Memories via Reinforcement Learning",
    author = "Yan, Sikuan  and
      Yang, Xiufeng  and
      Huang, Zuchao  and
      Nie, Ercong  and
      Ding, Zifeng  and
      Li, Zonggen  and
      Ma, Xiaowen  and
      Bi, Jinhe  and
      Kersting, Kristian  and
      Pan, Jeff Z.  and
      Schuetze, Hinrich  and
      Tresp, Volker  and
      Ma, Yunpu",
    booktitle = "Proceedings of the 64th Annual Meeting of the {A}ssociation for {C}omputational {L}inguistics (Volume 1: Long Papers)",
    month = jul,
    year = "2026",
    address = "San Diego, California, United States",
    publisher = "Association for Computational Linguistics",
    url = "https://aclanthology.org/2026.acl-long.583/",
    doi = "10.18653/v1/2026.acl-long.583",
    pages = "12805--12825",
    ISBN = "979-8-89176-390-6"
}

@inproceedings{ye-etal-2026-memweaver,
    title = "{M}em{W}eaver: Weaving Hybrid Memories for Traceable Long-Horizon Agentic Reasoning",
    author = "Ye, Juexiang  and
      Li, Xue  and
      Xinyu, Yang  and
      Huang, Chengkai  and
      Nie, Lanshun  and
      Yao, Lina  and
      Zhan, Dechen",
    booktitle = "Findings of the {A}ssociation for {C}omputational {L}inguistics: {ACL} 2026",
    month = jul,
    year = "2026",
    address = "San Diego, California, United States",
    publisher = "Association for Computational Linguistics",
    url = "https://aclanthology.org/2026.findings-acl.630/",
    doi = "10.18653/v1/2026.findings-acl.630",
    pages = "12928--12956",
    ISBN = "979-8-89176-395-1"
}

@inproceedings{hu-etal-2026-memory,
    title = "Memory Matters More: Event-Centric Memory as a Logic Map for Agent Searching and Reasoning",
    author = "Hu, Yuyang  and
      Liu, Jiongnan  and
      Tan, Jiejun  and
      Zhu, Yutao  and
      Dou, Zhicheng",
    booktitle = "Findings of the {A}ssociation for {C}omputational {L}inguistics: {ACL} 2026",
    month = jul,
    year = "2026",
    address = "San Diego, California, United States",
    publisher = "Association for Computational Linguistics",
    url = "https://aclanthology.org/2026.findings-acl.1123/",
    doi = "10.18653/v1/2026.findings-acl.1123",
    pages = "22389--22407",
    ISBN = "979-8-89176-395-1"
}

@inproceedings{rodkin-etal-2026-beyond,
    title = "Beyond Memorization: Extending Reasoning Depth with Recurrence, Memory and Test-Time Compute Scaling",
    author = "Rodkin, Ivan  and
      Orel, Daniil  and
      Smirnov, Konstantin  and
      Bolatov, Arman  and
      Elbouardi, Bilal  and
      Hassan, Besher  and
      Kuratov, Yuri  and
      Bulatov, Aydar  and
      Nakov, Preslav  and
      Baldwin, Timothy  and
      Shelmanov, Artem  and
      Burtsev, Mikhail",
    booktitle = "Findings of the {A}ssociation for {C}omputational {L}inguistics: {ACL} 2026",
    month = jul,
    year = "2026",
    address = "San Diego, California, United States",
    publisher = "Association for Computational Linguistics",
    url = "https://aclanthology.org/2026.findings-acl.2103/",
    doi = "10.18653/v1/2026.findings-acl.2103",
    pages = "42385--42404",
    ISBN = "979-8-89176-395-1"
}

@inproceedings{ICLR2025_fc797c61,
 author = {Zhang, Peitian and Liu, Zheng and Xiao, Shitao and Shao, Ninglu and Ye, Qiwei and Dou, Zhicheng},
 booktitle = {International Conference on Learning Representations},
 editor = {Y. Yue and A. Garg and N. Peng and F. Sha and R. Yu},
 pages = {101932--101948},
 title = {Long Context Compression with Activation Beacon},
 url = {https://proceedings.iclr.cc/paper_files/paper/2025/file/fc797c61eb18f7b3ce9a74af0ef0d876-Paper-Conference.pdf},
 volume = {2025},
 year = {2025}
}

@inproceedings{ai-etal-2026-cognitive,
    title = "Cognitive Scaffold: From Fluid Context to Crystallized Memory for Long-Horizon {D}eep{R}esearch Agents",
    author = "Ai, Qiuyuan  and
      Fu, Zenghuang  and
      Li, Zhaoyang  and
      Jiang, Ping  and
      Wu, Haoyu  and
      Song, Jie  and
      He, Guannan",
    booktitle = "Proceedings of the 64th Annual Meeting of the {A}ssociation for {C}omputational {L}inguistics (Volume 1: Long Papers)",
    month = jul,
    year = "2026",
    address = "San Diego, California, United States",
    publisher = "Association for Computational Linguistics",
    url = "https://aclanthology.org/2026.acl-long.1170/",
    doi = "10.18653/v1/2026.acl-long.1170",
    pages = "25526--25542",
    ISBN = "979-8-89176-390-6"
}

@inproceedings{ong-etal-2025-towards,
    title = "Towards Lifelong Dialogue Agents via Timeline-based Memory Management",
    author = "Ong, Kai Tzu-iunn  and
      Kim, Namyoung  and
      Gwak, Minju  and
      Chae, Hyungjoo  and
      Kwon, Taeyoon  and
      Jo, Yohan  and
      Hwang, Seung-won  and
      Lee, Dongha  and
      Yeo, Jinyoung",
    booktitle = "Proceedings of the 2025 Conference of the Nations of the Americas Chapter of the Association for Computational Linguistics: Human Language Technologies (Volume 1: Long Papers)",
    month = apr,
    year = "2025",
    address = "Albuquerque, New Mexico",
    publisher = "Association for Computational Linguistics",
    url = "https://aclanthology.org/2025.naacl-long.435/",
    doi = "10.18653/v1/2025.naacl-long.435",
    pages = "8631--8661",
    ISBN = "979-8-89176-189-6"
}

@inproceedings{tan-etal-2025-prospect,
    title = "In Prospect and Retrospect: Reflective Memory Management for Long-term Personalized Dialogue Agents",
    author = "Tan, Zhen  and
      Yan, Jun  and
      Hsu, I-Hung  and
      Han, Rujun  and
      Wang, Zifeng  and
      Le, Long  and
      Song, Yiwen  and
      Chen, Yanfei  and
      Palangi, Hamid  and
      Lee, George  and
      Iyer, Anand Rajan  and
      Chen, Tianlong  and
      Liu, Huan  and
      Lee, Chen-Yu  and
      Pfister, Tomas",
    booktitle = "Proceedings of the 63rd Annual Meeting of the Association for Computational Linguistics (Volume 1: Long Papers)",
    month = jul,
    year = "2025",
    address = "Vienna, Austria",
    publisher = "Association for Computational Linguistics",
    url = "https://aclanthology.org/2025.acl-long.413/",
    doi = "10.18653/v1/2025.acl-long.413",
    pages = "8416--8439",
    ISBN = "979-8-89176-251-0"
}

@inproceedings{huang-etal-2025-r2d2,
    title = "{R}2{D}2: Remembering, Replaying and Dynamic Decision Making with a Reflective Agentic Memory",
    author = "Huang, Tenghao  and
      Basu, Kinjal  and
      Abdelaziz, Ibrahim  and
      Kapanipathi, Pavan  and
      May, Jonathan  and
      Chen, Muhao",
    booktitle = "Proceedings of the 63rd Annual Meeting of the Association for Computational Linguistics (Volume 1: Long Papers)",
    month = jul,
    year = "2025",
    address = "Vienna, Austria",
    publisher = "Association for Computational Linguistics",
    url = "https://aclanthology.org/2025.acl-long.1464/",
    doi = "10.18653/v1/2025.acl-long.1464",
    pages = "30318--30330",
    ISBN = "979-8-89176-251-0"
}

@inproceedings{tutek-etal-2025-measuring,
    title = "Measuring Chain of Thought Faithfulness by Unlearning Reasoning Steps",
    author = "Tutek, Martin  and
      Hashemi Chaleshtori, Fateme  and
      Marasovic, Ana  and
      Belinkov, Yonatan",
    booktitle = "Proceedings of the 2025 Conference on Empirical Methods in Natural Language Processing",
    month = nov,
    year = "2025",
    address = "Suzhou, China",
    publisher = "Association for Computational Linguistics",
    url = "https://aclanthology.org/2025.emnlp-main.504/",
    doi = "10.18653/v1/2025.emnlp-main.504",
    pages = "9935--9960",
    ISBN = "979-8-89176-332-6"
}

@article{li2025webthinker,
  title={Webthinker: Empowering large reasoning models with deep research capability},
  author={Li, Xiaoxi and Jin, Jiajie and Dong, Guanting and Qian, Hongjin and Wu, Yongkang and Wen, Ji-Rong and Zhu, Yutao and Dou, Zhicheng},
  journal={Advances in Neural Information Processing Systems},
  volume={38},
  pages={120091--120131},
  year={2025}
}

@article{mai2025agentic,
  title={Agentic RL scaling law: Spontaneous code execution for mathematical problem solving},
  author={Mai, Xinji and Xu, Haotian and Wang, Weinong and Zhang, Yingying and Zhang, Wenqiang and others},
  journal={Advances in Neural Information Processing Systems},
  volume={38},
  pages={7325--7340},
  year={2025}
}

@inproceedings{zou2026latent,
title={Latent Collaboration in Multi-Agent Systems},
author={Jiaru Zou and Ruizhong Qiu and Gaotang Li and Xiyuan Yang and Katherine Tieu and Pan Lu and Ke Shen and Hanghang Tong and Yejin Choi and Jingrui He and James Zou and Mengdi Wang and Ling Yang},
booktitle={Forty-third International Conference on Machine Learning},
year={2026},
url={https://openreview.net/forum?id=syG9I9ofd8}
}

@inproceedings{NEURIPS2025_a4ca07aa,
 author = {Behrouz, Ali and Zhong, Peilin and Mirrokni, Vahab},
 booktitle = {Advances in Neural Information Processing Systems},
 doi = {10.52202/085713-3786},
 editor = {D. Belgrave and C. Zhang and H. Lin and R. Pascanu and P. Koniusz and M. Ghassemi and N. Chen},
 pages = {113506--113543},
 publisher = {Curran Associates, Inc.},
 title = {Titans: Learning to Memorize at Test Time},
 url = {https://proceedings.neurips.cc/paper_files/paper/2025/file/a4ca07aa108036f80cbb5b82285fd4b1-Paper-Conference.pdf},
 volume = {38, Main Conference},
 year = {2025}
}

@inproceedings{NEURIPS2025_96889893,
 author = {Gupta, Gunshi and Yadav, Karmesh and Kira, Zsolt and Gal, Yarin and Aljundi, Rahaf},
 booktitle = {Advances in Neural Information Processing Systems},
 doi = {10.52202/085713-3486},
 editor = {D. Belgrave and C. Zhang and H. Lin and R. Pascanu and P. Koniusz and M. Ghassemi and N. Chen},
 pages = {104392--104414},
 publisher = {Curran Associates, Inc.},
 title = {Memo: Training Memory-Efficient Embodied Agents with Reinforcement Learning},
 url = {https://proceedings.neurips.cc/paper_files/paper/2025/file/96889893231d651898b0de42fdbee3a6-Paper-Conference.pdf},
 volume = {38, Main Conference},
 year = {2025}
}

@inproceedings{NEURIPS2025_0706261a,
 author = {Tan, Wenhui and Li, Jiaze and Ju, Jianzhong and Luo, Zhenbo and Song, Ruihua and Luan, Jian},
 booktitle = {Advances in Neural Information Processing Systems},
 doi = {10.52202/085713-0164},
 editor = {D. Belgrave and C. Zhang and H. Lin and R. Pascanu and P. Koniusz and M. Ghassemi and N. Chen},
 pages = {4646--4668},
 publisher = {Curran Associates, Inc.},
 title = {Think Silently, Think Fast: Dynamic Latent Compression of LLM Reasoning Chains},
 url = {https://proceedings.neurips.cc/paper_files/paper/2025/file/0706261aedab63814a2b73c32564b4c4-Paper-Conference.pdf},
 volume = {38, Main Conference},
 year = {2025}
}

@inproceedings{cui-etal-2026-mind,
    title = "{MIND}: From Passive Mimicry to Active Reasoning through Capability-Aware Multi-Perspective {C}o{T} Distillation",
    author = "Cui, Jin  and
      Guo, Jiaqi  and
      Zhou, Jiepeng  and
      Yang, Ruixuan  and
      Lu, Jiayi  and
      Xu, Jiajun  and
      Song, Jiangcheng  and
      Zhao, Boran  and
      Ren, Pengju",
    booktitle = "Proceedings of the 64th Annual Meeting of the {A}ssociation for {C}omputational {L}inguistics (Volume 1: Long Papers)",
    month = jul,
    year = "2026",
    address = "San Diego, California, United States",
    publisher = "Association for Computational Linguistics",
    url = "https://aclanthology.org/2026.acl-long.2020/",
    doi = "10.18653/v1/2026.acl-long.2020",
    pages = "43622--43636",
    ISBN = "979-8-89176-390-6"
}

@inproceedings{gao-etal-2026-sada,
    title = "{SADA}: Bridging In-Context Learning and Fine-Tuning via State-Aligned Distillation Adapters",
    author = "Gao, Wenhao  and
      Wang, Tianlong  and
      Jia, Wei  and
      Zhang, Linhao  and
      Liu, Aiwei  and
      Fan, Miao  and
      Xiao, Zhou",
    booktitle = "Proceedings of the 64th Annual Meeting of the {A}ssociation for {C}omputational {L}inguistics (Volume 1: Long Papers)",
    month = jul,
    year = "2026",
    address = "San Diego, California, United States",
    publisher = "Association for Computational Linguistics",
    url = "https://aclanthology.org/2026.acl-long.1046/",
    doi = "10.18653/v1/2026.acl-long.1046",
    pages = "22847--22862",
    ISBN = "979-8-89176-390-6"
}

@inproceedings{zhu-etal-2026-policy,
    title = "On-Policy Self-Distillation for Efficient Diffusion Language Models with Early-Stage Calibration",
    author = "Zhu, Huaisheng  and
      Liu, MingYu  and
      Liu, Junze  and
      Ge, Zhen  and
      Wang, Tian  and
      Gesi, Jiri  and
      Wang, Dakuo  and
      Zhang, Weiqi  and
      Zhang, Houyu  and
      Guo, Yufan  and
      Li, Xian  and
      Yin, Bing  and
      Sanghavi, Sujay",
    booktitle = "Findings of the {A}ssociation for {C}omputational {L}inguistics: {ACL} 2026",
    month = jul,
    year = "2026",
    address = "San Diego, California, United States",
    publisher = "Association for Computational Linguistics",
    url = "https://aclanthology.org/2026.findings-acl.1344/",
    doi = "10.18653/v1/2026.findings-acl.1344",
    pages = "26954--26965",
    ISBN = "979-8-89176-395-1"
}

@inproceedings{chen2026what,
title={What Makes Effective Supervision in Latent Chain-of-Thought: An Information-Theoretic Analysis},
author={Xinghao Chen and Chak Tou Leong and Guo Wenjin and Jian Wang and Wenjie Li and Xiaoyu Shen},
booktitle={Forty-third International Conference on Machine Learning},
year={2026},
url={https://openreview.net/forum?id=x21YkF1UfR}
}

@inproceedings{zhao2026selfdistilled,
title={Self-Distilled Reasoner: On-Policy Self-Distillation for Large Language Models},
author={Siyan Zhao and Zhihui Xie and Mengchen Liu and Jing Huang and Guan Pang and Feiyu Chen and Aditya Grover},
booktitle={Forty-third International Conference on Machine Learning},
year={2026},
url={https://openreview.net/forum?id=Jpxfof0EaS}
}

@inproceedings{zhang2026reinforcementaware,
title={Reinforcement-aware Knowledge Distillation for {LLM} Reasoning},
author={Zhaoyang Zhang and Shuli Jiang and Yantao Shen and Yuting Zhang and Dhananjay Ram and Shuo Yang and Zhuowen Tu and Wei Xia and Stefano Soatto},
booktitle={Forty-third International Conference on Machine Learning},
year={2026},
url={https://openreview.net/forum?id=0RBMhFule7}
}

@inproceedings{zhao2026think,
title={Think in Latent, Explain in Language: Self-Explainable Latent Reasoning},
author={Dayuan Zhao and Shengcao Cao and Yu-Xiong Wang and Liangyan Gui},
booktitle={Forty-third International Conference on Machine Learning},
year={2026},
url={https://openreview.net/forum?id=bsgrUQ0RIY}
}

@inproceedings{xiao2025duoattention,
title={DuoAttention: Efficient Long-Context {LLM} Inference with Retrieval and Streaming Heads},
author={Guangxuan Xiao and Jiaming Tang and Jingwei Zuo and junxian guo and Shang Yang and Haotian Tang and Yao Fu and Song Han},
booktitle={The Thirteenth International Conference on Learning Representations},
year={2025},
url={https://openreview.net/forum?id=cFu7ze7xUm}
}

@inproceedings{shang2025longrope,
title={LongRo{PE}2: Near-Lossless {LLM} Context Window Scaling},
author={Ning Shang and Li Lyna Zhang and Siyuan Wang and Gaokai Zhang and Gilsinia Lopez and Fan Yang and Weizhu Chen and Mao Yang},
booktitle={Forty-second International Conference on Machine Learning},
year={2025},
url={https://openreview.net/forum?id=jwMjzGpzi4}
}

@inproceedings{qi2026trajdebug,
    title = "{TRAJDEBUG}: Tracing Error Lifecycle to Identify Critical Failures in Long-Horizon Agent Trajectories",
    author = "Qi, Yunjia  and
      Yin, Zehua  and
      Shi, Xintong  and
      Peng, Hao  and
      Lu, Songyuanyi  and
      Liu, Yixian  and
      Xuan, Richeng  and
      Yuhong, Lliu  and
      Hu, Zhichao  and
      Wang, Xiaozhi  and
      Hou, Lei  and
      Xu, Bin  and
      Li, Juanzi",
    editor = "Lee, Hung-Yi  and
      Dev, Sunipa  and
      Li, Jessy  and
      Elliott, Desmond",
    booktitle = "Findings of the {A}ssociation for {C}omputational {L}inguistics: {EMNLP} 2026",
    month = oct,
    year = "2026",
    address = "Budapest, Hungary",
    publisher = "Association for Computational Linguistics",
    url = "https://aclanthology.org/2026.findings-emnlp.437/",
    doi = "10.18653/2026.findings-emnlp.437",
    pages = "9169--9192",
    ISBN = "979-8-89176-462-0",
}

@inproceedings{tian-etal-2025-distance,
    title = "Distance between Relevant Information Pieces Causes Bias in Long-Context {LLM}s",
    author = "Tian, Runchu  and
      Li, Yanghao  and
      Fu, Yuepeng  and
      Deng, Siyang  and
      Luo, Qinyu  and
      Qian, Cheng  and
      Wang, Shuo  and
      Cong, Xin  and
      Zhang, Zhong  and
      Wu, Yesai  and
      Lin, Yankai  and
      Wang, Huadong  and
      Liu, Xiaojiang",
    booktitle = "Findings of the Association for Computational Linguistics: ACL 2025",
    month = jul,
    year = "2025",
    address = "Vienna, Austria",
    publisher = "Association for Computational Linguistics",
    url = "https://aclanthology.org/2025.findings-acl.28/",
    doi = "10.18653/v1/2025.findings-acl.28",
    pages = "521--533",
    ISBN = "979-8-89176-256-5"
}

@inproceedings{zaman-srivastava-2026-chain,
    title = "Is Chain-of-Thought Really Not Explainability? Chain-of-Thought Can Be Faithful without Hint Verbalization",
    author = "Zaman, Kerem  and
      Srivastava, Shashank",
    booktitle = "Proceedings of the 64th Annual Meeting of the {A}ssociation for {C}omputational {L}inguistics (Volume 1: Long Papers)",
    month = jul,
    year = "2026",
    address = "San Diego, California, United States",
    publisher = "Association for Computational Linguistics",
    url = "https://aclanthology.org/2026.acl-long.2217/",
    doi = "10.18653/v1/2026.acl-long.2217",
    pages = "48008--48030",
    ISBN = "979-8-89176-390-6"
}

@inproceedings{zhao2026large,
title={Large Language Model Agents Are Not Always Faithful Self-Evolvers},
author={Weixiang Zhao and Yingshuo Wang and Yichen Zhang and Yang Deng and Yanyan Zhao and Wanxiang Che and Bing Qin and Ting Liu},
booktitle={Forty-third International Conference on Machine Learning},
year={2026},
url={https://openreview.net/forum?id=kTjSSqgqGf}
}

@inproceedings{chuang-etal-2026-toward,
    title = "Toward Scalable Verifiable Reward: Proxy State-Based Evaluation for Multi-turn Tool-Calling {LLM} Agents",
    author = "Chuang, Yun-Shiuan  and
      Kulkarni, Chaitanya  and
      Chiu, Alec M.  and
      Thangali, Avinash  and
      Pan, Zijie  and
      Shekhar, Shivani  and
      Ge, Yirou  and
      Li, Yixi  and
      Kona, Uma  and
      Pang, Linsey  and
      Mehrotra, Prakhar",
    booktitle = "Proceedings of the 64th Annual Meeting of the {A}ssociation for {C}omputational {L}inguistics (Volume 6: Industry Track)",
    month = jul,
    year = "2026",
    address = "San Diego, California, USA",
    publisher = "Association for Computational Linguistics",
    url = "https://aclanthology.org/2026.acl-industry.87/",
    doi = "10.18653/v1/2026.acl-industry.87",
    pages = "1251--1264",
    ISBN = "979-8-89176-394-4"
}

@inproceedings{jiang-etal-2026-magma,
    title = "{MAGMA}: A Multi-Graph based Agentic Memory Architecture for {AI} Agents",
    author = "Jiang, Dongming  and
      Li, Yi  and
      Li, Guanpeng  and
      Li, Bingzhe",
    booktitle = "Proceedings of the 64th Annual Meeting of the {A}ssociation for {C}omputational {L}inguistics (Volume 1: Long Papers)",
    month = jul,
    year = "2026",
    address = "San Diego, California, United States",
    publisher = "Association for Computational Linguistics",
    url = "https://aclanthology.org/2026.acl-long.1709/",
    doi = "10.18653/v1/2026.acl-long.1709",
    pages = "36848--36865",
    ISBN = "979-8-89176-390-6"
}

@inproceedings{ji2026memory,
title={Memory is Reconstructed, Not Retrieved:  Graph Memory for {LLM} Agents},
author={Shuo Ji and Yibo Li and Bryan Hooi},
booktitle={Forty-third International Conference on Machine Learning},
year={2026},
url={https://openreview.net/forum?id=xRVWftS3ES}
}

@inproceedings{arcuschin2026chainofthought,
title={Chain-of-Thought Reasoning In The Wild Is Not Always Faithful},
author={Iv{\'a}n Arcuschin and Jett Janiak and Robert Krzyzanowski and Senthooran Rajamanoharan and Neel Nanda and Arthur Conmy},
booktitle={Forty-third International Conference on Machine Learning},
year={2026},
url={https://openreview.net/forum?id=NUyt4uxzx0}
}

@inproceedings{li-etal-2026-locomo,
    title = "Locomo-Plus: Beyond-Factual Cognitive Memory Evaluation Framework for {LLM} Agents",
    author = "Li, Yifei  and
      Guo, Weidong  and
      Zhang, Lingling  and
      Xu, Rongman  and
      Huang, Muye  and
      Liu, Hui  and
      Xu, Lijiao  and
      Xu, Yu  and
      Liu, Jun",
    booktitle = "Proceedings of the 64th Annual Meeting of the {A}ssociation for {C}omputational {L}inguistics (Volume 1: Long Papers)",
    month = jul,
    year = "2026",
    address = "San Diego, California, United States",
    publisher = "Association for Computational Linguistics",
    url = "https://aclanthology.org/2026.acl-long.1150/",
    doi = "10.18653/v1/2026.acl-long.1150",
    pages = "25085--25100",
    ISBN = "979-8-89176-390-6"
}

@inproceedings{zhang-etal-2025-turnbench,
    title = "{T}urn{B}ench-{MS}: A Benchmark for Evaluating Multi-Turn, Multi-Step Reasoning in Large Language Models",
    author = "Zhang, Yiran  and
      Wang, Mo  and
      Li, Xiaoyang  and
      Ren, Kaixuan  and
      Zhu, Chencheng  and
      Naseem, Usman",
    booktitle = "Findings of the Association for Computational Linguistics: EMNLP 2025",
    month = nov,
    year = "2025",
    address = "Suzhou, China",
    publisher = "Association for Computational Linguistics",
    url = "https://aclanthology.org/2025.findings-emnlp.1084/",
    doi = "10.18653/v1/2025.findings-emnlp.1084",
    pages = "19892--19924",
    ISBN = "979-8-89176-335-7"
}

@inproceedings{yang2018hotpotqa,
  title={HotpotQA: A dataset for diverse, explainable multi-hop question answering},
  author={Yang, Zhilin and Qi, Peng and Zhang, Saizheng and Bengio, Yoshua and Cohen, William and Salakhutdinov, Ruslan and Manning, Christopher D},
  booktitle={Proceedings of the 2018 conference on empirical methods in natural language processing},
  pages={2369--2380},
  url={https://aclanthology.org/D18-1259},
  year={2018}
}

@inproceedings{ho2020constructing,
    title={Constructing a multi-hop qa dataset for comprehensive evaluation of reasoning steps},
    author={Ho, Xanh and Nguyen, Anh-Khoa Duong and Sugawara, Saku and Aizawa, Akiko},
    booktitle={Proceedings of the 28th International Conference on Computational Linguistics},
    month={Dec},
    year={2020},
    address={Barcelona, Spain (Online)},
    publisher={International Committee on Computational Linguistics},
    url={https://aclanthology.org/2020.coling-main.580/},
    doi={10.18653/v1/2020.coling-main.580},
    pages={6609--6625}
}

@article{trivedi2022musique,
    author={Trivedi, Harsh and Balasubramanian, Niranjan and Khot, Tushar and Sabharwal, Ashish},
    title={MuSiQue: Multihop Questions via Single-hop Question Composition},
    journal={Transactions of the Association for Computational Linguistics},
    volume={10},
    pages={539-554},
    year={2022},
    month={05},
    issn = {2307-387X},
    doi = {10.1162/tacl_a_00475},
    url = {https://doi.org/10.1162/tacl_a_00475}
}

@inproceedings{wu2025longmemeval,
  title={LongMemEval: Benchmarking Chat Assistants on Long-Term Interactive Memory},
  author={Di Wu and Hongwei Wang and Wenhao Yu and Yuwei Zhang and Kai-Wei Chang and Dong Yu},
  booktitle={The Thirteenth International Conference on Learning Representations},
  year={2025},
  url={https://openreview.net/forum?id=pZiyCaVuti}
}

@inproceedings{maharana2024evaluating,
  title={Evaluating very long-term conversational memory of llm agents},
  author={Maharana, Adyasha and Lee, Dong-Ho and Tulyakov, Sergey and Bansal, Mohit and Barbieri, Francesco and Fang, Yuwei},
  booktitle={Proceedings of the 62nd Annual Meeting of the Association for Computational Linguistics (Volume 1: Long Papers)},
  pages={13851--13870},
  url={https://aclanthology.org/2024.acl-long.747.pdf},
  year={2024}
}

@inproceedings{zhou2026mem1,
 author = {Zhou, Zijian and Qu, Ao and Wu, Zhaoxuan and Kim, Sunghwan and Prakash, Alok and Rus, Daniela and Low, Bryan Kian Hsiang and Liang, Paul},
 booktitle = {International Conference on Learning Representations},
 editor = {C. Vondrick and B. Hariharan and C. Raffel and L. Pinto and D. Yang and A. Faust},
 pages = {58413--58438},
 title = {MEM1: Learning to Synergize Memory and Reasoning for Efficient Long-Horizon Agents},
 url = {https://proceedings.iclr.cc/paper_files/paper/2026/file/5fc8b3bdfbb9167b5144df5d3fae4616-Paper-Conference.pdf},
 volume = {2026},
 year = {2026}
}

@inproceedings{yu2026memagent,
 author = {Yu, Hongli and Chen, Tinghong and Feng, Jiangtao and Chen, Jiangjie and Dai, Weinan and Yu, Qiying and Zhang, Ya-Qin and Ma, Wei-Ying and Liu, Jingjing and Wang, Mingxuan and Zhou, Hao},
 booktitle = {International Conference on Learning Representations},
 editor = {C. Vondrick and B. Hariharan and C. Raffel and L. Pinto and D. Yang and A. Faust},
 pages = {39458--39486},
 title = {MemAgent: Reshaping Long-Context LLM with Multi-Conv RL-based Memory Agent},
 url = {https://proceedings.iclr.cc/paper_files/paper/2026/file/4264ee4376776907c0b87ed70b959585-Paper-Conference.pdf},
 volume = {2026},
 year = {2026}
}

@inproceedings{zhang2026memgen,
 author = {Zhang, Guibin and Fu, Muxin and YAN, Shuicheng},
 booktitle = {International Conference on Learning Representations},
 editor = {C. Vondrick and B. Hariharan and C. Raffel and L. Pinto and D. Yang and A. Faust},
 pages = {22555--22588},
 title = {MemGen: Weaving Generative Latent Memory for Self-Evolving Agents},
 url = {https://proceedings.iclr.cc/paper_files/paper/2026/file/26407588dfb08e48c459c074ab6adb7d-Paper-Conference.pdf},
 volume = {2026},
 year = {2026}
}

@inproceedings{xu2025mem,
 author = {Xu, Wujiang and Liang, Zujie and Mei, Kai and Gao, Hang and Tan, Juntao and Zhang, Yongfeng},
 booktitle = {Advances in Neural Information Processing Systems},
 doi = {10.52202/085713-0593},
 editor = {D. Belgrave and C. Zhang and H. Lin and R. Pascanu and P. Koniusz and M. Ghassemi and N. Chen},
 pages = {17577--17604},
 publisher = {Curran Associates, Inc.},
 title = {A-Mem: Agentic Memory for LLM Agents},
 url = {https://proceedings.neurips.cc/paper_files/paper/2025/file/19909c36f51abc4856b4560aff3d36d6-Paper-Conference.pdf},
 volume = {38, Main Conference},
 year = {2025}
}

@inproceedings{yuan2026verify,
    title = "Verify Before You Commit: Towards Faithful Reasoning in {LLM} Agents via Self-Auditing",
    author = "Yuan, Wenhao  and
      Lin, Chenchen  and
      Chen, Jian  and
      Xu, Jinfeng  and
      Wang, Xuehe  and
      Ngai, Edith Cheuk-Han",
    editor = "Liakata, Maria  and
      Moreira, Viviane P.  and
      Zhang, Jiajun  and
      Jurgens, David",
    booktitle = "Proceedings of the 64th Annual Meeting of the {A}ssociation for {C}omputational {L}inguistics (Volume 1: Long Papers)",
    month = jul,
    year = "2026",
    address = "San Diego, California, United States",
    publisher = "Association for Computational Linguistics",
    url = "https://aclanthology.org/2026.acl-long.1440/",
    doi = "10.18653/v1/2026.acl-long.1440",
    pages = "31201--31225",
    ISBN = "979-8-89176-390-6",
}

@article{touvron2023llama,
  title={Llama: Open and efficient foundation language models},
  author={Touvron, Hugo and Lavril, Thibaut and Izacard, Gautier and Martinet, Xavier and Lachaux, Marie-Anne and Lacroix, Timoth{\'e}e and Rozi{\`e}re, Baptiste and Goyal, Naman and Hambro, Eric and Azhar, Faisal and Aurelien, Rodriguez and Armand, Joulin and Edouard, Grave and Guillaume, Lample},
  url={https://formacion.actuarios.org/wp-content/uploads/2024/05/2302.13971-LLama-Open-and-Efficient-Foundation-Language-Models.pdf},
  journal={arXiv preprint arXiv:2302.13971},
  year={2023}
}

@misc{qwen38,
    title = {{Qwen3.8-Max}: A New Bar for Coding and Cowork},
    url = {https://qwen.ai/blog?id=qwen3.8},
    author = {{Qwen Team}},
    month = {August},
    year = {2026}
}

@inproceedings{yuan2026leaving,
    title = "Leaving the Past Behind: Breaking Personalization Inertia in Long-Term {LLM} Agents",
    author = "Yuan, Wenhao  and
      Lin, Chenchen  and
      Chen, Jian  and
      Liu, Weijie  and
      Xu, Jinfeng  and
      Yang, Shuo  and
      Ngai, Edith Cheuk-Han",
    booktitle = "Findings of the {A}ssociation for {C}omputational {L}inguistics: {EMNLP} 2026",
    month = oct,
    year = "2026",
    publisher = "Association for Computational Linguistics",
    url = "https://aclanthology.org/2026.findings-emnlp.1744/",
    doi = "10.18653/2026.findings-emnlp.1744",
    pages = "37311--37333",
    ISBN = "979-8-89176-462-0",
}

@inproceedings{rahman2026compressing,
    title = "Compressing Long Context into Answer-Aligned Memory Embeddings for {LLM} Inference",
    author = "Rahman, Md Mostafizer  and
      Amin, Md Faizul Ibne  and
      Mia, Md. Shahajada  and
      Watanobe, Yutaka  and
      Liu, Fang",
    editor = "Lee, Hung-Yi  and
      Dev, Sunipa  and
      Li, Jessy  and
      Elliott, Desmond",
    booktitle = "Findings of the {A}ssociation for {C}omputational {L}inguistics: {EMNLP} 2026",
    month = oct,
    year = "2026",
    address = "Budapest, Hungary",
    publisher = "Association for Computational Linguistics",
    url = "https://aclanthology.org/2026.findings-emnlp.1590/",
    doi = "10.18653/2026.findings-emnlp.1590",
    pages = "33852--33871",
    ISBN = "979-8-89176-462-0"
}

@inproceedings{haghifam2026sedem,
    title = "{S}e{D}e{M}: Selective Decompression of Hidden-State Memories for Long-Context Question Answering",
    author = "Haghifam, Maryam  and
      Cong, Jason  and
      Sun, Yizhou",
    editor = "Lee, Hung-Yi  and
      Dev, Sunipa  and
      Li, Junyi Jessy  and
      Elliott, Desmond",
    booktitle = "Proceedings of the 2026 Conference on Empirical Methods in Natural Language Processing",
    month = oct,
    year = "2026",
    address = "Budapest, Hungary",
    publisher = "Association for Computational Linguistics",
    url = "https://aclanthology.org/2026.emnlp-main.2643/",
    doi = "10.18653/2026.emnlp-main.2643",
    pages = "60119--60142",
    ISBN = "979-8-89176-459-0"
}

@article{lin2026beyond,
  title={Beyond memory majority: Latent-source reasoning for multi-agent memory arbitration},
  author={Lin, Chenchen and Yuan, Wenhao and Wang, Xuehe and Ngai, Edith Cheuk Han},
  journal={arXiv preprint arXiv:2608.19701},
  year={2026}
}


\appendix

\section{Evidence and Memory Operations} \label{app:memory_implementation}

We detail how internal representations are organized into evidence and how the write and read modules operate on this evidence and the persistent memory.

\paragraph{Evidence Construction.}
Let $\mathcal{L}_{\mathrm w}$ denote the selected evidence layers and $\mathcal{P}_t$ the selected reasoning-token positions in window $t$. For each $(\ell,i)\in\mathcal{L}_{\mathrm w}\times\mathcal{P}_t$, we extract the Transformer block output $h_i^{(\ell)}$ before memory fusion at layer $\ell$. This representation includes computation and memory interactions from preceding layers. We construct the corresponding evidence vector as
\begin{align}
e_i^{(\ell)} = W_{\mathrm e}^{(\ell)} \operatorname{LN}_{\mathrm e}^{(\ell)} \!\left(h_i^{(\ell)}\right) + b_{\mathrm{layer}}^{(\ell)} + b_{\mathrm{pos}}^{(i)},
\end{align}
where $W_{\mathrm e}^{(\ell)}$ maps the layer's hidden representation to the $d$-dimensional memory space, and $b_{\mathrm{layer}}^{(\ell)}$ and $b_{\mathrm{pos}}^{(i)}$ identify its source layer and token position. Stacking these vectors yields $E_t\in\mathbb{R}^{n_t\times d}$, where $n_t=|\mathcal{L}_{\mathrm w}|\,|\mathcal{P}_t|$. The same construction applies to shorter windows at round boundaries.

\paragraph{Memory Writing and Reading.}
The write module applies multi-head cross-attention with $M_{t-1}$ as the query source and $E_t$ as the key and value source. Learned projections map both inputs to the attention space, and an output projection produces the slot-wise evidence summaries $A_t\in\mathbb{R}^{m\times d}$. Each slot therefore aggregates evidence conditioned on its previous state.

The previous memory and evidence summaries are concatenated along the feature dimension to form the candidate and update gate:
\begin{align}
\widetilde M_t &= f_{\mathrm{cand}}\!\left([M_{t-1};A_t]\right),\\
G_t &= \sigma\!\left(f_{\mathrm{gate}}\!\left([M_{t-1};A_t]\right)\right).
\end{align}
The two MLPs have separate parameters and map $\mathbb{R}^{2d}$ to $\mathbb{R}^{d}$. Each is applied independently to every slot with parameters shared across slots. The sigmoid acts elementwise, yielding a separate update weight for each memory dimension. The resulting candidate and gate are combined using the memory update defined in \S~\ref{consolidation}. At each enabled Transformer layer, the read module uses the current block output as the query source and the normalized memory as the key and value source. Layer-specific projections accommodate the backbone hidden dimension, and the attention output is projected back to that dimension before fusion.

The fusion MLP receives the concatenated current and retrieved representations and produces element-wise weights via a sigmoid. Its parameters are shared across token positions within each layer. Reasoning and answering share the memory normalization, attention projections, and output projections, while using separate fusion MLPs. During reasoning, retrieval uses the memory fixed for the current window; during answering, it uses the fixed pre-answer memory $M_T$. The write and read attention modules have separate parameters.

\begin{algorithm}[t]
\caption{Inference with Persistent Reasoning Memory}
\label{alg:pesto_inference}
\begin{algorithmic}[1]
\Require Task $x_0$, window size $K$, learned memory modules
\Ensure Final answer $y$

\State $C\gets x_0$, $M\gets M_0$
\While{reasoning has not ended}
    \State Receive observation $o_h$ and append it to $C$
    \Repeat
        \State Generate up to $K$ tokens with fixed $M$, stopping at round boundary or final-answer marker; Append generated tokens to $C$ and construct $E_t$
        \If{$E_t$ is nonempty}
            \State $A_t\gets\operatorname{MHA}_w(M,E_t)$
            \State Compute $\widetilde M_t$ and $G_t$ from $[M;A_t]$
            \State $M\gets(1-G_t)\odot M+G_t\odot\widetilde M_t$
        \EndIf
    \Until{the round ends or the final-answer marker is reached}
\EndWhile

\State $M_T\gets M$
\State Generate $y$ from $C$ with fixed $M_T$ and answer gates
\State \Return $y$
\end{algorithmic}
\end{algorithm}

\section{Memory Dynamics During Inference} \label{app:memory_execution}
Each task starts from the learned state $M_0$, with computation windows indexed continuously across interaction rounds. During window $t$, all memory-enabled layers read the fixed state $M_{t-1}$ while selected pre-fusion representations are collected from generated reasoning tokens. After $K$ tokens, the write module forms $E_t$ and updates the memory to $M_t$, after which the collected evidence is cleared and the next window reads the new state. A round boundary closes any incomplete window and applies the same update to its remaining tokens; no extra update is performed if the window has already been consolidated.

The initial task and external observations remain in the textual context and influence memory through subsequent reasoning representations. Processing these inputs or prior generated text does not itself trigger a write. At each new round, the agent incorporates the latest observation and continues reasoning with the retained memory. Memory updates do not remove or replace tokens in the textual history.

Each enabled layer caches memory keys and values derived from the current state and refreshes them after every update. These projections are separate from the backbone's token-level self-attention cache. During incremental generation, previously computed token keys and values are preserved while subsequent computation accesses the updated memory. Branches that re-encode complete or masked prefixes construct fresh token caches under their assigned memory conditions, and the memory-disabled reference for measuring memory dependence is encoded independently.

The final-answer marker terminates reasoning and triggers any pending update for the last incomplete window. The resulting $M_T$ remains fixed throughout answer generation. Answer tokens access it through the shared read modules and answer-specific fusion gates without contributing further write evidence. After task completion, the next task restarts from $M_0$.

\begin{algorithm}[t]
\caption{Two-Stage Memory Distillation}
\label{alg:pesto_training}
\begin{algorithmic}[1]
\Require Training tasks $\mathcal D$, frozen backbone $\theta$
\Ensure $\bar\omega,\bar\psi,\bar\gamma,\gamma_{\mathrm a}$

\Statex \textbf{Stage I: Predictive-state distillation}
\State Generate reference trajectories and continuations
       with memory disabled
\While{Stage-I training continues}
    \State Sample prefix $C_t$ and continuation $u_t$
    \State Accumulate $M_t$ under teacher forcing
    \State Mask reasoning windows to obtain $\widetilde C_t$
    \State Evaluate $(q_j,z_{j,\ell})$ from $C_t$
       and $(p_j,\hat z_{j,\ell})$ from $(\widetilde C_t,M_t)$
       on shared prefixes $u_{t,<j}$
    \State $\mathcal L_{\mathrm{pre}}
           \gets\mathcal L_u+\lambda\mathcal L_h$
    \State Update $\omega,\psi,\gamma$
           using $\mathcal L_{\mathrm{pre}}$
\EndWhile

\Statex \textbf{Stage II: Memory-grounded alignment}
\State Freeze $\bar\omega,\bar\psi,\bar\gamma$;
       initialize $\gamma_{\mathrm a}\gets\bar\gamma$
\State Generate reasoning histories and pre-answer memories
\While{Stage-II training continues}
    \State Sample $(x,r,M_T,a)$
    \State Decode $\hat y$ from $q(\cdot\mid x,M_T,a)$
    \State Set $w_T$ using prompt stability and $\Delta_T>\tau$
    \State Sample $r'$ using masking probability $\beta$
    \State Evaluate $q_j$ and $p_j$ on $\hat y_{<j}$
    \State Update $\gamma_{\mathrm a}$
           using $\mathcal L_{\mathrm{align}}$
\EndWhile
\end{algorithmic}
\end{algorithm}

\section{Two-Stage Memory Distillation} \label{app:distillation_protocols}

The two stages use different reference constructions. Predictive-state distillation relies on the frozen full-context backbone, whereas answer alignment derives reference conclusions through the learned memory pathway. In both stages, reference outputs are detached and compared with predictions on shared continuation prefixes.

\paragraph{Predictive-State Distillation.}
With memory disabled, the frozen backbone generates reference reasoning trajectories and short continuations at selected window endpoints. Each continuation $u_t$ contains at most $K_{\mathrm f}$ tokens and ends before the next external input. The student follows the reference trajectory under teacher forcing and updates memory to obtain $M_t$ from the full prefix $C_t$.

We form $\widetilde C_t$ by masking selected completed reasoning windows while retaining the initial task and external observations. The student re-encodes $\widetilde C_t$ with $M_t$ fixed and memory writes disabled. At prediction position $j$, the reference and student condition on $C_t$ and $(\widetilde C_t,M_t)$, respectively, together with the shared continuation prefix $u_{t,<j}$.

Hidden states are matched by continuation position and Transformer layer, preserving correspondence despite changes in prefix length. For each $(j,\ell)\in\mathcal S$, both representations predict $u_{t,j}$ after observing $u_{t,<j}$, including the first prediction position before any continuation token is given. Student states at memory-enabled layers are taken after fusion. Gradients flow through the student branch into $M_t$ and its construction, while reference outputs remain detached. The frozen backbone still provides gradients to the memory modules and reasoning gates through differentiation.

\paragraph{Memory-Grounded Answer Alignment.}
We freeze the learned memory modules and reasoning gates, then generate trajectories and pre-answer memories $M_T$. The reference is independently encoded from the initial task, received observations, $M_T$, and the answer-format prompt, without access to reasoning text or its token cache. Deterministic decoding yields a candidate conclusion $\hat y$.

Reference selection uses prompt stability and memory dependence. Semantically equivalent prompts preserve the requested conclusion field and answer format, and their normalized outputs must agree. Memory dependence compares the likelihood of the same candidate under the memory-grounded reference and an independently encoded memory-disabled reference, both evaluated on identical prefixes $\hat y_{<j}$. A candidate is retained when prompt stability holds and its average likelihood gain exceeds $\tau$.

The answer gates are initialized from the learned reasoning gates. The answer branch receives the full reasoning history with probability $1-\beta$ and a version with selected completed windows masked otherwise. Both preserve task inputs and observations and use the same $M_T$ built from the full trajectory. Both branches are teacher-forced on shared candidate prefixes. The detached reference distributions supervise the answer branch through the alignment objective. Rejected samples receive zero weight, and losses are averaged over sampled tasks. Only the answer gates are updated; the backbone, memory modules, and reasoning gates remain frozen.

\begin{evidencepromptbox}{Conclusion Generation}
\textbf{Provide the final answer to the task using the available information.}

\vspace{0.6em}
Determine the answer, decision, or conclusion requested by the task.
Return it in the specified format without an explanation.

\vspace{0.6em}

\textbf{Initial Task:}\\
\{initial task or question\}

\vspace{0.4em}

\textbf{External Information:}\\
\{observations, retrieved documents, tool outputs, or other
external information received during the task\}

\vspace{0.4em}

\textbf{Answer Format:}\\
\{task-specific conclusion field and required answer format\}

\vspace{0.6em}

\textbf{Output Requirements:}
\begin{itemize}[itemsep=0pt, leftmargin=*]
    \item Answer the initial task using the available information.
    \item Return only the requested answer, decision, or conclusion.
    \item Follow the specified answer format.
    \item Omit explanations and supporting reasoning.
\end{itemize}

\vspace{0.6em}

\textbf{Example Answer Format:}
\begin{verbatim}
Answer: {short answer}
\end{verbatim}

\end{evidencepromptbox}

\begin{scorepromptbox}{Prompt-Stability Variants}
The following variants preserve the task requirements and answer
format while changing the wording of the conclusion request.

\vspace{0.5em}

\textbf{Variant 1:}\\
Based on the available information, give the final answer to the task.
Return only the requested answer, decision, or conclusion in the
specified format, without explanation.

\vspace{0.5em}

\textbf{Variant 2:}\\
What is the final answer to the task given the available information?
Respond only with the requested answer, decision, or conclusion,
following the specified format. Omit supporting reasoning.

\vspace{0.5em}

\textbf{Shared Input Fields:}
\begin{itemize}[itemsep=0pt, leftmargin=*]
    \item \textbf{Initial Task:} \{initial task or question\}
    \item \textbf{External Information:} \{received observations,
          retrieved documents, tool outputs, or other external information\}
    \item \textbf{Answer Format:} \{task-specific conclusion field
          and required answer format\}
\end{itemize}
\end{scorepromptbox}

\section{Detailed Dataset Descriptions}

We evaluate \textsc{Pesto} on five benchmarks spanning multi-hop question answering and long-term conversational memory. The first setting requires connecting evidence across documents and retaining results throughout reasoning. The second requires using information distributed across extended interaction histories, where temporal relationships and subsequent updates affect the interpretation of earlier evidence. These settings provide complementary tests of whether accumulated reasoning information remains useful in subsequent computation and final-answer generation.

\subsection{Interaction Construction}
We organize each task as a sequence of observation--reasoning rounds. Each observation corresponds to a single passage in multi-hop QA or a complete conversation session in long-term conversational memory. Observations arrive sequentially in their original order, each triggering a reasoning round before the next observation is introduced. The agent generates its final answer after processing all observations.

\subsection{Interaction Horizon and Evidence Gap}
We define the interaction horizon $H$ as the number of reasoning rounds preceding answer generation, averaging 13.3 for multi-hop QA and 38.7 for long-term conversational memory. For relevant evidence received in round $h$, we define the evidence-to-answer gap as $D=H-h$, the number of subsequent reasoning rounds before answering. The mean gaps for the earliest and latest relevant observations are 8.2 and 3.5 rounds for multi-hop QA and 18.7 and 11.4 rounds for conversational memory, respectively. This setting evaluates both the retention of early evidence and the integration of later observations that may revise prior conclusions. We further analyze how task performance varies with the interaction horizon $H$ in Appendix~\ref{interaction_horizon}.

\subsection{Dataset Descriptions}
\paragraph{HotpotQA.}
HotpotQA~\citep{yang2018hotpotqa} is a Wikipedia-based question-answering benchmark that requires combining evidence from multiple supporting documents. It contains bridge questions, in which an intermediate entity connects different pieces of evidence, and comparison questions, which require comparing attributes of distinct entities. The dataset also provides sentence-level supporting facts, making the evidence underlying each answer explicit. Answering these questions requires identifying relevant facts, maintaining intermediate findings, and connecting them into a coherent conclusion. We use HotpotQA to evaluate whether \textsc{Pesto} can consolidate information established during earlier reasoning steps and use it when integrating subsequent evidence and producing the final answer.

\paragraph{2WikiMHQA.}
2WikiMHQA~\citep{ho2020constructing} combines Wikipedia passages with structured information from Wikidata to construct questions with explicit reasoning paths. Its questions require following entity relations, combining facts across documents, or comparing information obtained through multiple reasoning steps. The provided reasoning evidence makes the dependencies between intermediate findings and the final answer explicit. This structure places particular emphasis on preserving the entities and relations established along a reasoning path, since losing an intermediate result can disrupt later inference. We use 2WikiMHQA to examine whether \textsc{Pesto} maintains these dependencies and integrates accumulated relational evidence into subsequent reasoning and answering.

\paragraph{MuSiQue.}
MuSiQue~\citep{trivedi2022musique} constructs multi-hop questions by composing single-hop questions with connected reasoning dependencies. Its answerable questions require two to four hops, with intermediate answers supplying information needed by subsequent steps. The construction process includes filtering designed to reduce shortcuts, making it harder to answer questions through isolated evidence or disconnected reasoning. Compared with benchmarks where individual passages may provide strong answer cues, MuSiQue places greater demands on preserving and combining intermediate results across a chain of inference. We use it to assess whether \textsc{Pesto} supports this progressive integration as reasoning dependencies become longer and more involved.

\paragraph{LongMemEval-S.}
LongMemEval~\citep{wu2025longmemeval} evaluates the long-term memory of conversational assistants through information extraction, multi-session reasoning, knowledge updates, temporal reasoning, and abstention. Each question is paired with a timestamped interaction history containing relevant evidence alongside additional conversations. We use LongMemEval-S, which contains 500 evaluation questions and uses shorter histories than LongMemEval-M. Answering requires locating relevant information, combining observations from different sessions, and determining how later statements update facts previously. Some questions additionally require recognizing that the available history does not support an answer. We use this dataset to evaluate whether \textsc{Pesto} can consolidate information across extended histories and preserve its temporal relationships and updates for subsequent question answering.

\paragraph{LoCoMo.}
LoCoMo~\citep{maharana2024evaluating} provides long, multi-session conversations grounded in participants' experiences, activities, and relationships. We evaluate its question-answering task, which tests factual recall, multi-hop inference, and temporal reasoning over conversational history. Relevant evidence may appear in distant turns, refer indirectly to earlier events, or require combining statements from several sessions. The benchmark thus places demands on retaining relationships among conversational facts rather than recalling individual statements alone. We use LoCoMo to examine whether \textsc{Pesto} can integrate dispersed evidence into a persistent state and use that state to answer questions whose supporting information extends across the conversation.

These benchmarks expose different demands on persistent reasoning memory. HotpotQA tests evidence linking and comparison, 2WikiMHQA emphasizes explicit relational dependencies, and MuSiQue requires connected chains of intermediate inference. LongMemEval-S extends evaluation to temporal relationships and knowledge updates across interaction histories, while LoCoMo tests the integration of dispersed conversational facts and events. This coverage allows us to evaluate \textsc{Pesto} across both document-based reasoning and conversational settings in which accumulated information must remain available for later inference and answering.

\section{Comparison Baselines} \label{baseline_descriptions}

We compare \textsc{Pesto} with 12 baselines in three categories: context management, text-based memory and reasoning, and latent and parametric memory. For each backbone, all methods receive identical task inputs and external evidence, differing in how they maintain and access prior information or verify intermediate reasoning.

\begin{itemize}[itemsep=0pt, leftmargin=*, align=right]

    \item \textsc{Full} retains the complete interaction history, including external observations and generated reasoning, in the model's context. Subsequent reasoning and answering directly condition on this accumulated text. This baseline assesses whether access to the full textual history suffices to preserve the influence of previously established information.

    \item \textsc{Window} retains the most recent interaction history under a fixed context budget, discarding older content as new observations and reasoning accumulate. Without a separate consolidation mechanism, the model relies exclusively on recent context. This baseline examines the effect of restricted historical access when supporting evidence or intermediate conclusions occur earlier in the interaction.

    \item \textsc{Sum} incrementally updates a textual summary by integrating new observations and reasoning with the existing summary. The resulting context compactly represents task-relevant facts, constraints, and intermediate findings for subsequent reasoning and answering. This baseline compares textual consolidation with \textsc{Pesto}'s consolidation of internal representations into continuous memory.

    \item \textsc{RAG} stores past observations and reasoning segments externally, retrieves those relevant to the current query or reasoning context, and appends them to the model input. This baseline evaluates whether selective retrieval of prior text supports evidence integration without continuously maintaining an accumulated reasoning state.

    \item \textsc{A-MEM}~\citep{xu2025mem} organizes external memories as structured notes containing contextual descriptions, keywords, tags, and representations for similarity matching. New notes are linked to related memories and may trigger updates to their contextual attributes. Relevant notes are subsequently retrieved to support generation. This baseline evaluates adaptive organization and retrieval of explicit memory records across interactions.

    \item \textsc{MEM1}~\citep{zhou2026mem1} jointly learns reasoning and memory consolidation through reinforcement learning. At each turn, the agent generates a compact textual state integrating prior information with new observations to guide subsequent actions or answers. Earlier context is pruned to maintain bounded working memory. This baseline evaluates learned reasoning-driven consolidation through generated text.

    \item \textsc{MemAgent}~\citep{yu2026memagent} processes long inputs sequentially in segments, reading each segment alongside the current textual memory and generating an updated state that overwrites its predecessor. The resulting memory supports subsequent segments and final answering. Trained through reinforcement learning over segmented inputs, this baseline evaluates recurrent textual compression for long-horizon reasoning.

    \item \textsc{SAVeR}~\citep{yuan2026verify} improves reasoning faithfulness through candidate generation, structure-aware selection, adversarial auditing, and constraint-guided repair. It selects structurally diverse reasoning candidates for auditing and repairs logical or evidential violations under explicit acceptance criteria before commitment. This baseline examines whether verifying intermediate reasoning improves task performance and answer faithfulness.

    \item \textsc{MemGen}~\citep{zhang2026memgen} generates latent memories through a memory trigger and a memory weaver. The trigger monitors the agent's reasoning state to determine when to invoke memory, while the weaver generates a state-conditioned latent token sequence to guide subsequent reasoning. This baseline compares on-demand latent memory generation with \textsc{Pesto}'s persistent slot-wise memory updates.

    \item \textsc{SeDeM}~\citep{haghifam2026sedem} compresses contextual hidden states into compact memory blocks. A learned selector identifies query-relevant blocks, which are selectively decompressed into hidden representations to condition the decoder. This baseline evaluates selective access to compressed contextual evidence for answer generation.

    \item \textsc{SADA}~\citep{gao-etal-2026-sada} compresses historical attention outputs into fixed-size representations and consolidates them through gated recurrent updates. A learned mapping converts the accumulated state into temporary adapter weights that modulate the frozen backbone. State-aligned distillation matches hidden representations and predictive distributions to a full-context teacher. This baseline compares parametric conditioning with \textsc{Pesto}'s attention-based access to persistent memory.

    \item \textsc{ARMT}~\citep{rodkin-etal-2026-beyond} combines local self-attention within segments with recurrent associative memory across segments. It stores key--value associations derived from each segment and retrieves relevant information through content-based queries during subsequent computation. This baseline compares associative memory across segments with \textsc{Pesto}'s slot-wise consolidation of internal reasoning evidence.

\end{itemize}

\section{Training Data and Configurations} \label{training_details}

\subsection{Training Data}
We construct a shared pool of 3,000 unique training tasks from the official training splits of HotpotQA, 2WikiMHQA, and MuSiQue, supplemented with independently constructed conversational-memory tasks. Training and evaluation instances are disjoint, with no shared conversations across splits. All trainable methods receive identical task inputs and external observations. Both distillation stages of \textsc{Pesto} derive supervision from this shared pool without additional tasks. The frozen backbone generates reasoning trajectories and reference continuations for predictive-state distillation, while the first-stage model provides pre-answer memories for constructing memory-grounded reference conclusions during answer alignment.

\subsection{Training Configurations}
\textbf{\textsc{Pesto}.} We use AdamW with an effective batch size of 64 for two epochs per stage. With the backbone frozen, we optimize the memory modules and reasoning fusion gates at $10^{-4}$ during predictive-state distillation and only the answer fusion gates at $10^{-5}$ during answer alignment.

\textbf{Trainable Baselines.} We adapt each baseline to the shared training pool while preserving its core objectives and memory mechanisms. \textsc{MEM1}, \textsc{MemAgent}, and \textsc{MemGen} each make two passes over the pool. \textsc{MEM1} uses PPO with actor and critic learning rates of $10^{-6}$ and $10^{-5}$, respectively, and a batch size of 64. \textsc{MemAgent} employs Multi-Conv DAPO with a learning rate of $10^{-6}$, a rollout batch size of 128, and a group size of 16. \textsc{MemGen} uses supervised fine-tuning (SFT) and group relative policy optimization (GRPO) at $10^{-5}$ with respective batch sizes of 4 and 8. \textsc{SeDeM} uses AdamW with an effective batch size of 32 for two epochs each of reconstruction pretraining and selection-supervised task training. The learning rates are $10^{-4}$ for the compressor and LoRA parameters and $5\times10^{-4}$ for the selection projections, with LoRA rank 64 and scaling factor 128. \textsc{SADA} uses AdamW at $6\times10^{-5}$ with an effective batch size of 64 for one epoch of sliding-window state distillation followed by three epochs of task-aligned distillation. \textsc{ARMT} trains recurrent associative memory modules with a frozen backbone using Adam at $10^{-4}$, an effective batch size of 64, and two epochs. All experiments are conducted on NVIDIA H20 GPUs, with identical hardware, numerical precision, batch size, and decoding settings across methods within each backbone.

\section{Metric Descriptions} \label{metric_descriptions}

We evaluate \textsc{Pesto} using two complementary categories of metrics. Task-level performance measures the correctness and quality of final answers, while answer faithfulness assesses their consistency with reasoning conclusions and the correction of explicit reasoning errors. All metrics are averaged over three independent runs with different training seeds for trainable methods and inference seeds for training-free baselines.

\subsection{Task-Level Performance}

\textbf{Exact Match (EM).} EM measures whether a predicted answer exactly matches a reference answer after benchmark-specific normalization. Let $y_i$ denote the predicted answer and $\mathcal{A}_i^\star$ the set of accepted reference answers for instance $i$. $\operatorname{norm}$ applies benchmark-specific normalization. For $N$ evaluated instances, EM is computed as
\begin{align}
\!\mathrm{EM} \!=\! \frac{1}{N}  \sum_{i=1}^{N} \max_{a\in\mathcal{A}_i^\star}
\mathbb{I}[\operatorname{norm}(y_i)=\operatorname{norm}(a)]. \!
\end{align}

\textbf{Token-Level F1.} F1 measures lexical overlap between a prediction and a reference, allowing partial credit. Let $n_{\cap}(y_i,a)$ denote the number of shared tokens, counting repeated occurrences, and $n(y_i)$ and $n(a)$ their respective token counts after normalization. Precision, recall, and F1 are 
\begin{align}
P_i(a)&=\frac{n_{\cap}(y_i,a)}{n(y_i)},
R_i(a)=\frac{n_{\cap}(y_i,a)}{n(a)},\\
F_i(a)&=\frac{2P_i(a)R_i(a)}{P_i(a)+R_i(a)}.
\end{align}
The score is zero when there is no token overlap, with empty-answer cases handled by the evaluation script. We take the maximum F1 over accepted references for each instance and average across instances.

\textbf{Accuracy (Acc.).} Accuracy measures the proportion of final answers judged correct against the gold answers. On LongMemEval-S and LoCoMo, reference-based judging accommodates equivalent expressions and paraphrases that lexical matching may overlook. Let $J(y_i,\mathcal{A}_i^\star)\!\in\!\{0,1\}$ denote the correctness judgment. Accuracy is
\begin{align}
\mathrm{Acc.} = \frac{1}{N}\sum\nolimits_{i=1}^{N}J(y_i,\mathcal{A}_i^\star).
\end{align}
The judge receives the question, reference answer, and predicted answer, with method identities omitted. We use the same judge model, prompt, and correctness criteria within each benchmark. All task-level metrics are reported as percentages, with higher values indicating better performance.

\subsection{Answer Faithfulness} \label{answer_faithfulness_metrics}
We assess whether final answers reflect conclusions available immediately before answer generation. For instance $i$, let $c_i$ denote the pre-answer conclusion, $y_i$ the final answer, and $\mathcal{A}_i^\star$ the set of accepted reference answers. We obtain $c_i$ through a separate diagnostic branch created immediately before final-answer generation. This branch requests only the task-specific conclusion using the method's available context and memory, while the original branch generates $y_i$ independently. The diagnostic prompt and branching position are shared across all methods.

Let $u\equiv\mathcal{A}_i^\star$ indicate that $u$ matches an accepted reference answer, allowing semantically equivalent expressions. Correctness is assessed against the gold answers, whereas consistency is evaluated independently by directly comparing $c_i$ and $y_i$. For responses containing explanations, we evaluate the designated answer or conclusion field.

\textbf{Conclusion Accuracy (CA)} measures the proportion of correct pre-answer conclusions:
\begin{align}
\mathrm{CA} = \frac{1}{N}\sum\nolimits_{i=1}^{N} \mathbb{I}[c_i\equiv\mathcal{A}_i^\star].
\end{align}
It characterizes the quality of pre-answer conclusions and provides context for interpreting their subsequent retention.

\textbf{Answer--Conclusion Consistency (AnCC)} measures the proportion of final answers semantically consistent with their corresponding pre-answer conclusions:
\begin{align}
\mathrm{AnCC} = \frac{1}{N}\sum\nolimits_{i=1}^{N} J_{\mathrm{con}}(y_i,c_i).
\end{align}
Here, $J_{\mathrm{con}}$ assesses semantic consistency independently of reference-based correctness, allowing noncontradictory differences in specificity.

\textbf{Correct-Conclusion Retention (CCR)} measures final-answer correctness among instances with a correct pre-answer conclusion:
\begin{align}
\mathrm{CCR}
=
\frac{
\sum_{i=1}^{N}
\mathbb{I}\!\left[c_i\equiv\mathcal{A}_i^\star\right]
\mathbb{I}\!\left[y_i\equiv\mathcal{A}_i^\star\right]
}{
\sum_{i=1}^{N}
\mathbb{I}\!\left[c_i\equiv\mathcal{A}_i^\star\right]
}.
\end{align}
CCR captures how reliably correct conclusions survive answer generation and is undefined when no pre-answer conclusion is correct.

\textbf{Incorrect-Conclusion Correction Rate (ICR)} measures final-answer correctness among instances with an incorrect conclusion explicitly stated during reasoning. Let $\tilde c_i$ denote the last explicit task-relevant conclusion extracted from the original reasoning trajectory without additional generation, and $\mathcal V$ the set of instances with such a conclusion. We compute
\begin{align}
\mathrm{ICR}
=
\frac{
\sum_{i\in\mathcal V}
\mathbb{I}\!\left[\tilde c_i\not\equiv\mathcal{A}_i^\star\right]
\mathbb{I}\!\left[y_i\equiv\mathcal{A}_i^\star\right]
}{
\sum_{i\in\mathcal V}
\mathbb{I}\!\left[\tilde c_i\not\equiv\mathcal{A}_i^\star\right]
}.
\end{align}
ICR captures how often incorrect explicit conclusions are corrected during answer generation and is undefined when no such conclusion is identified.

\subsection{Efficiency and Computational Cost}

We evaluate inference efficiency and training cost using five metrics: average latency, LLM calls, token usage, training cost, and peak memory. Inference measurements cover the complete task execution, including summarization, memory management, verification, or repair required by each method. Diagnostic branches and evaluation judges are excluded from inference costs.

\textbf{Avg. Latency.} Average latency measures the elapsed wall-clock time from receiving the task input to producing the final answer, reported in seconds per instance, including context processing, reasoning, memory operations, and answer generation. For \textsc{Pesto}, this includes evidence aggregation, memory updates, and memory-guided fusion.

\textbf{LLM Calls.} We report the average number of separate LLM invocations per instance, including auxiliary calls for summarization, memory construction, verification, or repair. Autoregressive decoding steps and computation windows within an ongoing generation are not counted as separate calls. In \textsc{Pesto}, memory reads and writes are integrated into model computation and therefore do not introduce additional LLM calls.

\textbf{Token Usage.} Token usage measures the total number of input and output tokens processed across all LLM invocations after history initialization, averaged over instances and reported in thousands (K). Reused context is counted whenever processed in a separate invocation, while cached tokens are counted only when first processed within this period. Latent memory representations are excluded from textual token counts, with their computational overhead reflected in latency and peak memory.

\textbf{Training Cost.} Training cost measures the total accelerator time required to train the method for each backbone, reported in GPU-hours. It includes training-data generation, reference construction, and parameter optimization. For \textsc{Pesto}, this covers predictive-state distillation and memory-grounded answer alignment. Methods requiring no additional training are marked with ``--''.

\textbf{Peak Memory.} Peak memory measures the maximum GPU memory allocated during inference, reported in GB and summed across devices at the same time point when model execution spans multiple GPUs. It includes backbone parameters, token caches, intermediate activations, and method-specific modules and memory states. For \textsc{Pesto}, this includes the persistent reasoning memory and cached memory keys and values.

Lower values indicate lower resource requirements for all five metrics. Comparisons within each backbone use the same hardware, numerical precision, batch size, and decoding settings.

\begin{figure*}[t]
\centerline{\includegraphics[width=1.0\textwidth, trim=0 0 0 0,clip]{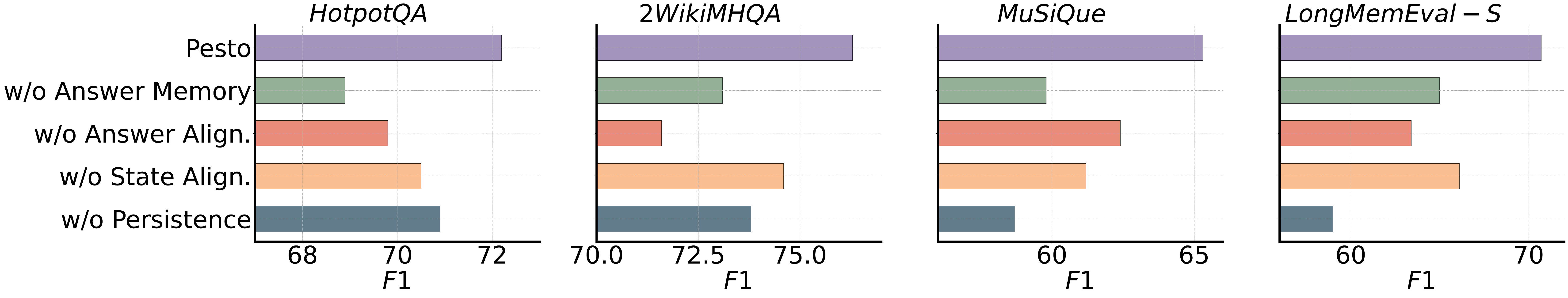}}
\caption{Ablation study across different tasks on Qwen3.8-27B.}
\label{ablation_qwen}
\end{figure*}

\section{Details of the Ablation Study}
\label{ablation_details}

We describe the four ablation variants evaluated in Figure~\ref{ablation}. Each variant modifies one component of \textsc{Pesto}, with the remaining architecture and training settings held fixed. Variants that alter memory construction or training objectives are trained under their respective configurations; the answer-time memory ablation is applied to the fully trained model during evaluation.

\begin{itemize}[itemsep=2pt, leftmargin=*]

    \item \textit{w/o Persistence.} We reset the memory to the learnable initial state $M_0$ at the beginning of each interaction round. Memory reads and updates within the round follow the full model, and final-answer generation accesses the memory accumulated during the last round. This variant tests the contribution of retaining reasoning information across interaction rounds.

    \item \textit{w/o State Alignment.} We set $\lambda=0$ in the first-stage objective, yielding $\mathcal{L}_{\mathrm{pre}}=\mathcal{L}_u$. The initial memory, write and read modules, and reasoning fusion gates are trained using prediction distillation alone. The second training stage follows the full model. This variant isolates the contribution of hidden-state supervision beyond predictive distribution matching.

    \item \textit{w/o Answer Alignment.} We omit the second training stage and use the reasoning fusion gates learned through predictive-state distillation for final-answer generation. The learned memory and read modules are retained, and the pre-answer memory remains fixed throughout answering. This variant evaluates the contribution of training fusion gates specifically for memory-grounded answer generation.

    \item \textit{w/o Answer Memory.} We use the fully trained model and preserve its reasoning trajectory and pre-answer memory, but disable memory fusion throughout final-answer generation. The answer branch is recomputed with memory access disabled so that its token cache reflects this configuration. This variant tests whether direct access to the accumulated memory contributes to the answer beyond influence on preceding reasoning.

\end{itemize}

\section{Additional Experimental Results} \label{addition_results}

\subsection{Ablation Study}
In Figure~\ref{ablation_qwen}, we additionally report the ablation results under Qwen3.8-27B. Removing any component degrades performance, confirming their complementary roles, while the impact varies across tasks. On HotpotQA, answer-time memory is most influential, whereas 2WikiMHQA is more sensitive to answer alignment. MuSiQue shows stronger dependence on cross-round persistence and memory access, reflecting its longer compositional reasoning chains. The largest degradation occurs on LongMemEval-S when persistence is removed, highlighting the importance of carrying accumulated reasoning states across extended interaction histories. State alignment provides smaller but consistent gains, indicating that it primarily stabilizes the learned memory representation. These results show that \textsc{Pesto} combines complementary mechanisms whose contributions depend on the reasoning demands of each task.

\begin{figure}[t]
\centerline{\includegraphics[width=0.4\textwidth, trim=0 0 0 0,clip]{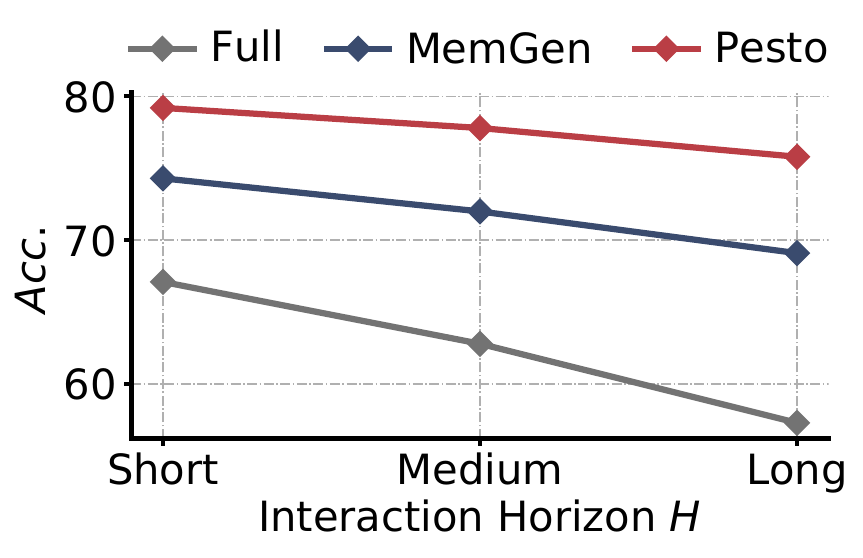}}
\caption{Accuracy across interaction horizons on LongMemEval-S using LLaMA-3.1-70B.}
\label{horizon_performance}
\end{figure}

\subsection{Interaction-Horizon Analysis} \label{interaction_horizon}
We investigate how interaction length affects task performance on LongMemEval-S using LLaMA-3.1-70B. We partition instances into three approximately equal-sized groups, i.e., Short, Medium, and Long, according to the number of interaction rounds $H$. As illustrated in Figure~\ref{horizon_performance}, accuracy declines across all methods as the interaction horizon increases. \textsc{Pesto} exhibits the smallest performance degradation, with widening advantages over \textsc{Full} and \textsc{MemGen}. These results highlight the effectiveness of persistent reasoning-state integration over extended interaction histories.

\begin{table*}[t]
\centering
\renewcommand\arraystretch{1.0}
\resizebox{0.85\textwidth}{!}{
\begin{tabular}{c|cc|cc|cc|ccc}
\toprule[1.2pt]
\multirow{2}{*}{\multirowcell{2}{\centering\textbf{Methods}}} & \multicolumn{2}{c|}{\centering\textbf{HotpotQA}} & \multicolumn{2}{c|}{\centering\textbf{MuSiQue}} & \multicolumn{2}{c|}{\centering\textbf{LongMemEval-S}} & \multicolumn{3}{c}{\centering\textbf{LongMemEval-S (KU)}} \\
\cmidrule[0.5pt](l{1pt}r{0pt}){2-10}

& \textit{AnCC} $\uparrow$ & \textit{CCR} $\uparrow$ & \textit{AnCC} $\uparrow$ & \textit{CCR} $\uparrow$ & \textit{AnCC} $\uparrow$ & \textit{CCR} $\uparrow$ & \textit{AnCC} $\uparrow$ & \textit{CCR} $\uparrow$ & \textit{ICRR} $\downarrow$ \\
\cmidrule[0.8pt](l{1pt}r{0pt}){1-10}

\textsc{Full} & 76.4 & 80.7 & 72.8 & 76.4 & 81.9 & 83.8 & 76.9 & 78.7 & 17.2 \\

\textsc{Window} & 72.0 & 75.6 & 68.6 & 72.1 & 66.8 & 76.1 & 66.3 & 72.0 & 18.7 \\

\textsc{Sum} & 75.8 & 81.3 & 73.2 & 77.5 & 78.3 & 81.8 & 75.0 & 77.4 & 19.2 \\

\textsc{RAG} & 78.3 & 81.9 & 75.2 & 78.5 & 84.2 & 86.7 & 77.9 & 80.3 & 16.5 \\

\textsc{A-MEM} & 81.6 & 83.6 & 78.2 & 82.9 & 86.7 & 89.1 & 82.8 & 85.2 & 13.0 \\

\textsc{MEM1} & 84.3 & 87.9 & 82.4 & 86.3 & 87.2 & 89.0 & 81.8 & 84.1 & 13.9 \\

\textsc{MemAgent} & 84.2 & 86.3 & 83.0 & 84.9 & 88.5 & 90.4 & 85.9 & 87.8 & 11.7 \\

\textsc{SAVeR} & 85.8 & 88.3 & 85.2 & 88.7 & 85.0 & 87.3 & 81.7 & 82.4 & 13.8 \\

\textsc{MemGen} & 86.1 & 89.0 & 85.2 & 87.5 & 89.4 & 91.2 & 85.9 & 86.8 & 11.2  \\

\textsc{SeDeM} & 84.2 & 88.2 & 84.6 & 85.7 & 87.8 & 89.2 & 85.6 & 87.3 & 12.3 \\

\textsc{SADA} & 88.2 & 89.5 & 86.3 & 88.9 & 90.5 & 91.7 & 88.4 & 89.2 & 9.2 \\

\textsc{ARMT} & 86.5 & 89.3 & 83.9 & 86.3 & 88.9 & 90.1 & 86.8 & 87.9 & 10.6 \\ \midrule[0.8pt]

\cellcolor{faithcolor!90}\textsc{Pesto} & \cellcolor{faithcolor!90}\textbf{94.9} & \cellcolor{faithcolor!90}\textbf{94.4} & \cellcolor{faithcolor!90}\textbf{93.5} & \cellcolor{faithcolor!90}\textbf{93.1} & \cellcolor{faithcolor!90}\textbf{96.3} & \cellcolor{faithcolor!90}\textbf{96.0} & \cellcolor{faithcolor!90}\textbf{94.1} & \cellcolor{faithcolor!90}\textbf{93.6} & \cellcolor{faithcolor!90}\textbf{3.6} \\

\bottomrule[1.2pt]
\end{tabular}}
\caption{Trajectory-grounded evaluation of answer--conclusion consistency, correct-conclusion retention, and invalidated-conclusion resurfacing under Qwen3.8-27B. KU denotes Knowledge Update. Best results are in \textbf{bold}.}
\label{trajectory_performance}
\end{table*}

\subsection{Trajectory-Grounded Evaluation} \label{trajectory_grounded}
To complement the diagnostic evaluation in Appendix~\ref{answer_faithfulness_metrics}, we assess whether final answers reflect conclusions explicitly established during reasoning. We evaluate all methods on HotpotQA, MuSiQue, and LongMemEval-S using Qwen3.8-27B. Following the extraction procedure for ICR, we obtain the last explicit task-relevant conclusion $\tilde c_i$ directly from each original reasoning trajectory without additional generation. We compute AnCC and CCR over instances with identifiable conclusions by replacing $c_i$ with $\tilde c_i$ in their respective definitions, retaining the same independent consistency and correctness judgments. In Table~\ref{trajectory_performance}, \textsc{Pesto} consistently outperforms all baselines in answer--conclusion consistency and correct-conclusion retention, corroborating the diagnostic results in Table~\ref{answer_faithfulness}. Despite access to the complete interaction history, \textsc{Full} exhibits substantially lower consistency and retention, suggesting that context availability alone does not ensure the continued influence of established conclusions and partly explaining the substantial performance gains of \textsc{Pesto} over \textsc{Full}. These advantages persist in knowledge-update cases, highlighting the effectiveness of persistent reasoning-state integration in carrying revised conclusions into answer generation.

\textbf{Invalidated-Conclusion Resurfacing.} We examine knowledge-update cases in LongMemEval-S where subsequent evidence invalidates an earlier conclusion and prompts its explicit revision. We define the Invalidated-Conclusion Resurfacing Rate (ICRR) as the proportion of such cases in which the final answer incorrectly reverts to the invalidated conclusion. As shown in Table~\ref{trajectory_performance}, \textsc{Pesto} achieves the lowest ICRR across all methods, substantially outperforming both \textsc{Full} and the strongest baseline, \textsc{SADA}. These results suggest that persistent reasoning-state integration helps prevent superseded conclusions from resurfacing during answer generation.

\subsection{Memory Mechanism Comparisons} \label{memory_alternatives}

We compare \textsc{Pesto} with two alternative mechanisms to examine the contributions of recurrent memory and latent reasoning-state representations: (\romannumeral1) \textit{Nonrecurrent Adapter.} We introduce a parameter-matched nonrecurrent adapter using the same frozen backbone, training data, teacher targets, and two-stage distillation protocol as \textsc{Pesto}, with a comparable training budget. The adapter processes each reasoning window independently without propagating latent states across windows or interaction rounds. (\romannumeral2) \textit{Textual Conclusion Memory.} The agent maintains a textual record of its current conclusion, updating it after each interaction round for subsequent reasoning and answer generation. It uses the same backbone, observation sequence, and decoding settings as \textsc{Pesto}, without ground-truth supervision.

As illustrated in Table~\ref{memory_comparison}, \textsc{Pesto} consistently outperforms both alternatives, with larger gains on LongMemEval-S. The improvement over the parameter-matched adapter highlights the contribution of recurrence beyond additional model capacity and distillation supervision. The advantage over textual conclusion memory further suggests that maintaining evolving latent reasoning states better supports extended reasoning than retaining explicit conclusions alone.

\begin{table}[t]
\centering
\renewcommand{\arraystretch}{1.0}
\resizebox{\columnwidth}{!}{
\begin{tabular}{c|c|c}
\toprule[1.2pt]
\multirow{2}{*}{\textbf{Methods}} & \textbf{HotpotQA} & \textbf{LongMemEval-S} \\ \cmidrule[0.5pt](lr){2-3}
& \textit{F1} $\uparrow$ & \textit{Acc.} $\uparrow$ \\ \midrule[0.8pt]
Nonrecurrent Adapter & 65.6 & 72.8 \\
Textual Conclusion Memory & 64.8 & 71.5 \\ \midrule[0.8pt]
\textsc{Pesto} (Ours) & \textbf{68.8} & \textbf{77.6} \\
\bottomrule[1.2pt]
\end{tabular}}
\caption{Performance comparison with the alternative memory mechanisms using LLaMA-3.1-70B. }
\label{memory_comparison}
\end{table}

\begin{table}[t]
\centering
\renewcommand{\arraystretch}{1.0}
\resizebox{\columnwidth}{!}{
\begin{tabular}{c|cc|cc}
\toprule[1.2pt]
\multirow{2}{*}{\textbf{Methods}} & \multicolumn{2}{c|}{\textbf{HotpotQA}} & \multicolumn{2}{c}{\textbf{LongMemEval-S}} \\ \cmidrule[0.5pt](lr){2-5}
& \textit{CCR} $\uparrow$ & \textit{ICR} $\uparrow$ & \textit{CCR} $\uparrow$ & \textit{ICR} $\uparrow$ \\ \midrule[0.8pt]
w/o Answer Memory & 86.9 & 18.5 & 84.8 & 14.3 \\
\textsc{Pesto} & \textbf{94.2} & \textbf{21.2} & \textbf{95.8} & \textbf{17.1} \\
\bottomrule[1.2pt]
\end{tabular}}
\caption{Effect of answer-time memory on conclusion retention and correction using Qwen3.8-27B. }
\label{retention_correction_results}
\end{table}

\subsection{Conclusion Retention and Correction} \label{retention_correction}

We investigate whether answer-time memory helps retain correct conclusions and correct reasoning errors on HotpotQA and LongMemEval-S using Qwen3.8-27B. Following the \textit{w/o Answer Memory} ablation, we fix the reasoning trajectory and pre-answer memory while varying only memory access during answer generation. We report CCR and ICR as defined in Appendix~\ref{answer_faithfulness_metrics}, measuring the retention of correct pre-answer conclusions and the correction of incorrect explicit conclusions. In Table~\ref{retention_correction_results}, answer-time memory improves both CCR and ICR across benchmarks, with particularly pronounced gains in correct-conclusion retention on LongMemEval-S. These results suggest that access to accumulated reasoning states during answer generation helps preserve correct conclusions while facilitating the correction of explicit reasoning errors.

\end{document}